\ifdefined\pdfminorversion\pdfminorversion=7\fi
\PassOptionsToPackage{numbers,sort&compress}{natbib}
\documentclass[5p,twocolumn,10pt,times]{elsarticle}

\usepackage{amsmath}
\usepackage{newtxtext,newtxmath}
\usepackage{booktabs,multirow}
\usepackage{xspace}
\usepackage[labelfont=bf,textfont=it,font=footnotesize]{caption}
\usepackage{microtype}
\usepackage{enumitem}
\usepackage{url}
\usepackage{hyperref}
\hypersetup{
    colorlinks=true,
    linkcolor={blue},
    citecolor={blue},
    urlcolor={blue},
    breaklinks=true
}

\newcommand{\crefx}[2]{\hyperref[#2]{#1~\ref*{#2}}}
\providecommand{\figref}{}\renewcommand{\figref}[1]{\crefx{Figure}{#1}}
\providecommand{\secref}{}\renewcommand{\secref}[1]{\crefx{Section}{#1}}
\providecommand{\eqnref}{}\renewcommand{\eqnref}[1]{\crefx{Eq.}{#1}}
\providecommand{\tabref}{}\renewcommand{\tabref}[1]{\crefx{Table}{#1}}

\usepackage{xcolor}

\newcommand{\vista}{VISTA-CAD\xspace}
\newcommand{\craft}{CRAFT\xspace}

\journal{Computer-Aided Design}

\begin{document}

\begin{frontmatter}

\title{\vista: Vision-Informed Structured Text-to-Parametric CAD with Deterministic Verification}

\author[1]{Mohammed Musthafa Rafi}
\author[1]{Aditya Balu}
\author[1]{Adarsh Krishnamurthy\texorpdfstring{\corref{cor1}}{}}
\ead{adarsh@iastate.edu}
\cortext[cor1]{Corresponding author}

\affiliation[1]{organization={Iowa State University},
            city={Ames},
            state={IA},
            country={USA}}


\begin{abstract}
Large language models (LLMs) can generate parametric CAD programs from text and images, but the generated programs often contain geometric errors. These errors can be made worse by self-correction loops, in which a vision-language model (VLM) inspects a render of the generated part and revises the program. We therefore present \vista, a system in which a VLM proposes edits to a CAD program but does not evaluate them. \vista first generates an initial program by identifying the components of the reference part, describing the part in an intermediate representation in which the dimensions are symbolic expressions, and compiling this representation into an editable CAD program. The initial program is then refined in an iterative loop, in which a VLM proposes edits after comparing renders of the generated part and the reference part from fixed camera views. The edits are then evaluated by a deterministic judge, which computes a per-view score of the agreement in silhouette, edges, and appearance between the part generated by the edited program and the reference part. An edit is accepted only if it passes an acceptance test, which requires the average score over the views to improve and does not allow the score of a view to decrease by more than a user-defined tolerance. Programs generated by other methods can also be refined in this loop, provided that their output can be rendered. We test \vista on the NopSCADlib and ABC benchmarks in OpenSCAD, a CAD scripting language, and on the BenchCAD Vision2Code benchmark in CadQuery, a Python CAD library. On these benchmarks, \vista reaches a higher voxel intersection over union (IoU) with the reference part than one-shot generation by LLMs, although on ABC the parts generated by the initial programs already have this higher IoU. Refinement reaches the highest IoU when the average score is used as the acceptance criterion and reaches the lowest when a VLM verdict, to which the per-view tolerance cannot be applied, is used instead. On BenchCAD, in which programs are generated from four views of a part, the IoU of \vista from one of these views is not significantly lower than its IoU from four views.
\end{abstract}


\end{frontmatter}

\begin{figure*}[t!]
\centering
\includegraphics[width=0.95\textwidth]{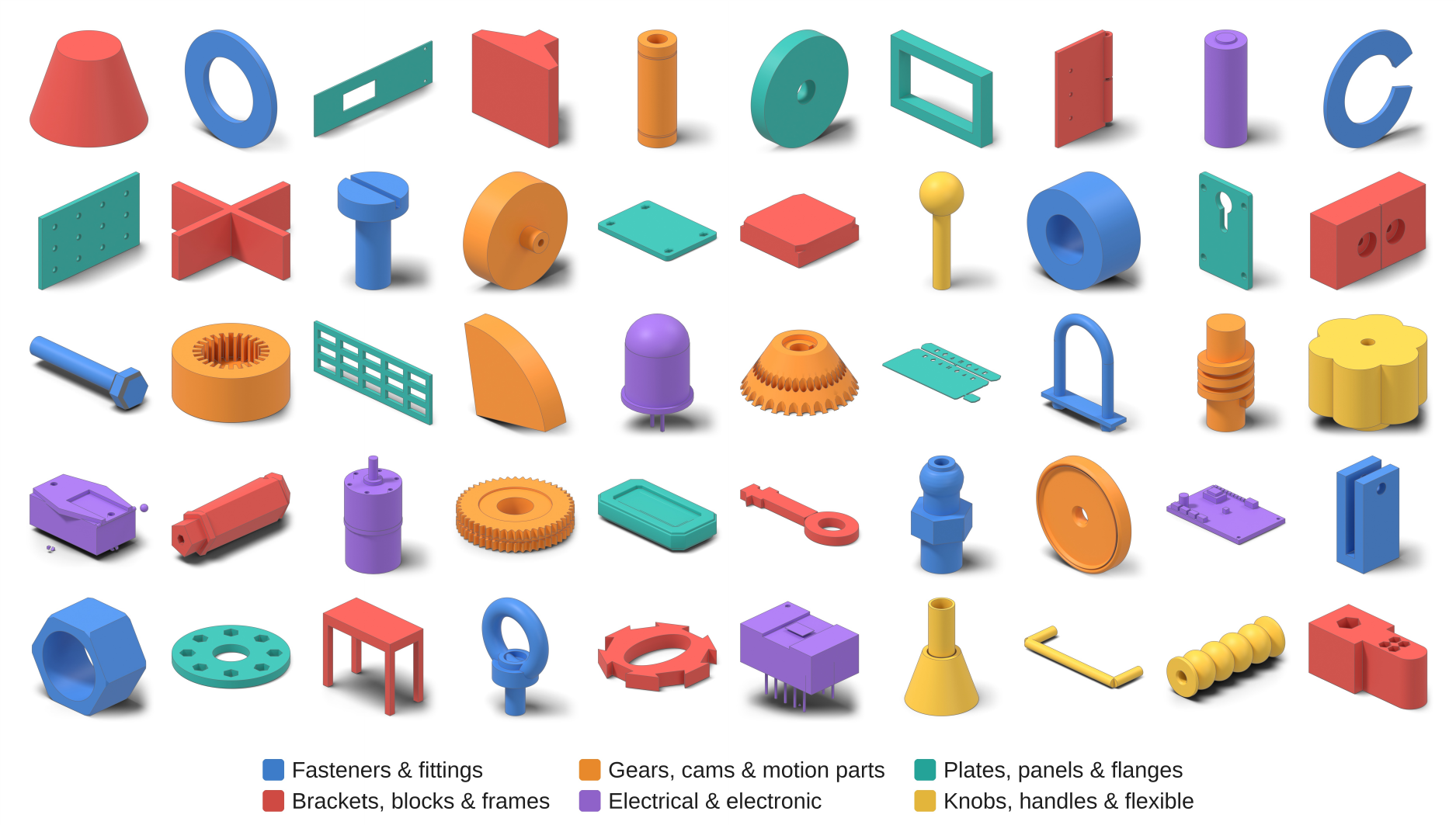}
\caption{Fifty parts generated by \vista, colored by part category. The parts are from BenchCAD (33), ABC (10), and NopSCADlib (7). These parts have been selected for shape diversity. The parts shown have a mean IoU of 0.83 and a minimum of 0.61.}
\label{fig:gallery}
\end{figure*}

\section{Introduction}
\label{sec:introduction}

A parametric computer-aided design (CAD) program describes a part as a sequence of modeling operations called features, such as sketches, extrusions, and Boolean operations, and defines the dimensions of these features as controllable parameters. Executing the program generates the geometry of the part. Recent large language models (LLMs) and vision-language models (VLMs) can generate such programs from descriptions in natural language or from images~\citep{zhang2026llmcad,text2cad2024,cadcoder2025,li2025llm4cad}. Our earlier system, \craft~\citep{rafi2026craft}, generates such programs using a multi-agent pipeline that includes error recovery. However, the geometry generated by these programs often deviates from the intended part. These deviations are difficult to detect from the program text alone and to correct without feedback from the geometry.

In free-form VLM self-correction, this feedback is obtained by executing the generated program and rendering the resulting part. A VLM compares the rendered image with views of the desired part (the reference) and is then asked to edit the program to remove the differences. This correction appears to be unreliable, probably because VLMs are poor judges of geometric agreement. Other researchers have found that the ratings of a VLM used as a judge (VLM-as-a-judge) correlate poorly with human assessments of CAD edits~\citep{neuralcadedit2026}. VLMs are also unreliable at comparing geometry across views~\citep{fu2024blink,yeh2026allangles}.

Proposing an edit to a program and deciding whether the edit improves the geometry are separable tasks. A VLM may still propose useful edits, even though it judges geometric agreement poorly. We therefore use the VLM only to propose edits and base acceptance decisions on a deterministic comparison of rendered views. For this comparison, the reference and a generated part are rendered from the same fixed viewpoints, so that corresponding views can be compared pixel by pixel. A \emph{deterministic judge} then scores the views of the generated part against the corresponding views of the reference and averages the resulting per-view scores. An edit is accepted only if it passes an \emph{acceptance test}, which requires the average score of the edited part to exceed that of the part before the edit by at least a small margin. The edit also fails the test if a per-view score falls by more than a small tolerance. Accepted edits therefore never lower the average score.

\begin{figure*}[t!]
\centering
\includegraphics[width=\textwidth]{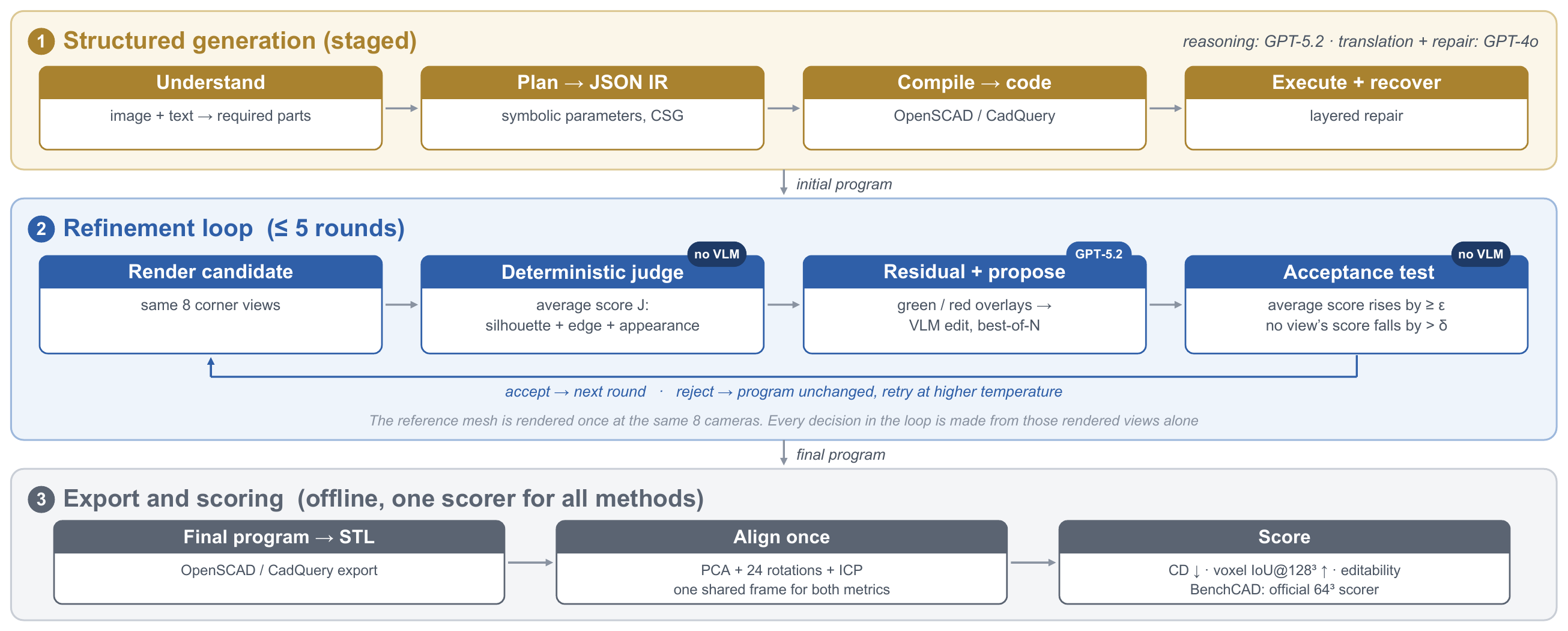}
\caption{Overview of \vista. The initial program is generated in the structured generation stage and is then refined in the image-space refinement loop (blue band).}
\label{fig:pipeline}
\end{figure*}

The key idea of this paper is the separation between the VLM that proposes edits and the deterministic judge. We develop \vista, a text-guided image-to-parametric-CAD generation system with an iterative refinement loop. \vista extends \craft~\citep{rafi2026craft}, which generates parametric CAD programs from text, images, or both. \craft identifies the components of the desired part, plans the part as an intermediate representation in which dimensions are symbolic expressions, and compiles this representation into a CAD program. \vista generates the initial CAD program using the same pipeline as \craft and then passes it to the refinement loop, in which edits proposed by a VLM are evaluated by the deterministic judge. \figref{fig:gallery} shows fifty parts generated by \vista, and \figref{fig:pipeline} gives an overview of the system.

Scoring a generated part against the reference from rendered views is, however, difficult. The views of the generated part and the reference can be compared pixel by pixel only if the parts are rendered in the same pose. A part that has the correct shape but is rotated relative to the reference can receive a low score. We therefore render the generated part and the reference using the same fixed cameras. In addition, silhouette overlap, the traditional basis for such scores~\citep{chen2003lfd,kato2018n3mr}, is insensitive to errors in features that lie inside the outline of a part, such as holes and pockets. For example, a bracket without its mounting holes has the same silhouette as the complete bracket from most viewing angles. The deterministic judge therefore combines three metrics computed per view: silhouette intersection over union (IoU), edge IoU, and appearance. Edge IoU is sensitive to internal features such as holes, and appearance is sensitive to surface relief and shading. The metrics are computed from the same pairs of views, so they may measure overlapping properties. We therefore compare the average score with other acceptance criteria (the scores used by the acceptance test), including each metric alone and a VLM verdict.

We evaluate \vista on the NopSCADlib~\citep{nopscadlib} and ABC~\citep{koch2019abc} benchmarks in OpenSCAD~\citep{openscad}, a CAD scripting language, and on the Vision2Code task of BenchCAD~\citep{benchcad2026} in CadQuery~\citep{cadquery}, a Python CAD library. We compare \vista with one-shot generation, in which a program is generated by a commercial LLM without feedback. Evaluations of agentic pipelines have been criticized for ignoring cost~\citep{kapoor2025agents}. We therefore report the token counts of the API calls in generation and refinement.

The contributions of this paper are:
\begin{itemize}
\item \vista, a parametric CAD generation system whose refinement loop separates proposing edits from evaluating them, with a VLM as the proposer and a deterministic judge of rendered views as the evaluator.
\item A deterministic judge that combines silhouette IoU, edge IoU, and appearance into a per-view score, and an acceptance test with a \emph{per-view condition}, under which this score may decrease by at most a small tolerance.
\item A controlled comparison of deterministic and VLM-based acceptance criteria in the refinement loop.
\item Implementations of \vista in OpenSCAD and CadQuery and their evaluation against one-shot generation on NopSCADlib, ABC, and BenchCAD, including the token counts of generation and refinement.
\end{itemize}

The rest of the paper is organized as follows. We review related work in \secref{sec:related}, describe \vista in \secref{sec:method}, and present the benchmarks and the evaluation protocol in \secref{sec:setup}. We report the results in \secref{sec:results}, discuss them and the limitations of \vista in \secref{sec:discussion}, and conclude in \secref{sec:conclusion}. The Supplementary Material includes the implementation details, the refinement runs, the API cost, the ablations, and further results for each benchmark.

\section{Related Work}
\label{sec:related}

\textbf{Text-to-CAD and image-to-CAD generation.} Most methods that generate CAD programs from text or images either learn the mapping from training data or prompt a frontier model without task-specific training. Supervised methods, which followed generative models of CAD construction sequences such as DeepCAD~\citep{wu2021deepcad}, train a model to map text or images directly to CAD construction sequences or code~\citep{text2cad2024,cadcoder2025,text2cadquery2025,li2025llm4cad}. In Zero-to-CAD~\citep{zerotocad2026}, a small VLM is fine-tuned and outperforms frontier models on in-distribution data. On out-of-distribution data, the fine-tuned VLM exceeds GPT-5.2~\citep{openai2025gpt52card} in IoU but has a lower execution success rate. This result suggests that the generalization gap of supervised methods is narrowing but has not closed. In zero-shot methods, by contrast, frontier models are prompted without task-specific training data~\citep{alrashedy2024cadcodeverify}. \craft~\citep{rafi2026craft} is also zero-shot, but it divides generation into planning stages and adds error recovery. Some commercial tools, such as Zoo Design Studio~\citep{zoodesignstudio}, also support the interactive creation of CAD parts from prompts. We are not aware, however, of published accuracy metrics for these tools or of tests of their outputs against reference geometry.

\textbf{The \craft generator.} \vista can refine programs whose output can be rendered, so it does not depend on a particular generator. The generator still matters, however, because the loop edits the initial program rather than generating a new one. Throughout this paper, the initial program is generated by \craft~\citep{rafi2026craft}, except on BenchCAD, where it is selected from two generated programs. \craft converts a text prompt, reference images, or both into a parametric OpenSCAD program in six stages. The symbolic expressions in the intermediate representation (IR) make \craft's outputs editable. \craft supports text, image, and multimodal input modes. In our experiments, the multimodal mode reaches the highest voxel IoU of these modes. The generation stage does not test its output deterministically against the reference views, so the refinement loop adds this test. Full details, recovery statistics, and ablations of the generation stage are given in \citet{rafi2026craft}.

\textbf{Refinement and self-correction.} Whether an LLM can improve its own output appears to depend largely on the source of the feedback~\citep{kamoi2024selfcorrection}. Iterative self-refinement improves LLM outputs in text domains~\citep{madaan2023selfrefine}. Without external feedback, however, LLMs often fail to correct their own reasoning and sometimes become less accurate after self-correction~\citep{huang2024selfcorrect}. In earlier CAD refinement methods, a model is either prompted with visual feedback~\citep{alrashedy2024cadcodeverify} or trained to edit programs~\citep{cadeditor2025,cadreasoner2026}. Evaluations of CAD editing and of multimodal LLM judges raise concerns about the reliability of VLMs, both as refiners and as judges of edits~\citep{mrcad2025,neuralcadedit2026,chen2024mllmjudge}. \vista differs from these CAD refinement methods in two ways. First, the models in the loop, including the VLM that proposes edits, are used zero-shot, without task-specific training. Second, acceptance is decided by a deterministic acceptance test, so edits are never accepted on the basis of a VLM's judgment. The concurrent systems CADENA~\citep{kabisov2026cadena} and CADFather~\citep{savrasov2026cadfather} reconstruct CAD programs from meshes with feedback from intermediate geometry. In contrast, \vista takes rendered views of the reference as input and bases the decisions in its loop on these views.

\textbf{Program synthesis with execution feedback.} In program synthesis, executing a program provides feedback that is largely independent of the assessment of the model that generated the program. Code generation improves when many candidate programs are sampled and checked by execution against unit tests~\citep{chen2021codex}. Code generation also improves when the execution results are returned to the model so that the model can debug its own code~\citep{chen2024selfdebug}. CAD programs are especially well suited to execution feedback, because the CAD kernel and the renderer are deterministic and run faster than model calls. In \vista, the acceptance decisions are based on the rendered geometry rather than on the model's own assessment of its output. The acceptance test of \vista is related to code repair that is accepted only when unit tests pass~\citep{chen2024selfdebug,olausson2024selfrepair}, but it uses a continuous, multi-view geometric score instead of discrete tests.

\textbf{Benchmarks.} Evaluations of CAD generation take their reference parts from public datasets. NopSCADlib~\citep{nopscadlib} provides mechanical components with catalog dimensions, ABC~\citep{koch2019abc} provides diverse CAD geometry, and Slice-100K~\citep{slice100k2024} provides printable models. BenchCAD~\citep{benchcad2026}, in contrast, standardizes the evaluation of image-to-code generation (Vision2Code) with a voxel-IoU score that is weighted by execution success, and it also includes question-answering and code-editing tasks. The BenchCAD maintainers re-score the entries of the BenchCAD leaderboard~\citep{benchcadleaderboard} with the official scorer and call these entries re-graded. The leaderboard is a suitable external test for refinement methods, because its re-graded entries are scored by the official scorer. OmniCAD~\citep{wang2026omnicad}, a concurrent benchmark, tests whether VLMs can select the parts of an assembly from a library and predict their poses and mate relations. Part geometry is not generated in this benchmark, so we do not evaluate \vista on it.
\section{\vista: Iterative Refinement with Deterministic Visual Verification}
\label{sec:method}

\subsection{Problem statement and constraints}
\label{subsec:setting}

\vista refines an initial parametric program $P_0$ toward a reference design, which is specified by rendered views $\mathcal{V}^{\mathrm{gt}} = \{v^{\mathrm{gt}}_1,\dots,v^{\mathrm{gt}}_m\}$ and optionally by text. The refined program $P^\star$ should match the reference geometry more closely than $P_0$. The refinement is subject to three constraints, which are motivated by our preliminary results with free-form VLM self-correction and by recent evaluations of CAD editing~\citep{neuralcadedit2026,mrcad2025}:

\begin{enumerate}
\item \textbf{Deterministic acceptance.} A learned model never decides whether an edit is an improvement. Instead, acceptance is computed deterministically from the rendered geometry. In the acceptance-criterion study, deterministic acceptance criteria and an acceptance criterion computed by a VLM are compared on the final 3D results.
\item \textbf{Monotonic average score.} The current program, which is initially $P_0$, is never replaced with a program that has a lower average score. The acceptance test enforces this constraint, because an edit fails the test unless it raises the average score by at least a margin.
\item \textbf{Decisions based only on rendered views.} The decisions during refinement are based only on rendered views of the reference and of the generated parts. Refinement therefore requires only information that a user could provide, namely views of the desired part from known cameras.
\end{enumerate}

\subsection{Fixed-camera rendering and per-view similarity metrics}
\label{subsec:views}

\vista renders the reference and the candidates (the parts generated during refinement) from the same fixed cameras, so that a view of a candidate is taken from the same direction as the corresponding view of the reference. A comparison with reference images of unknown camera pose, in contrast, requires a score that is invariant to rotations and reflections~\citep{chen2003lfd} and therefore cannot use information about pose. The OpenSCAD implementations for NopSCADlib and ABC use eight oblique cameras, four above and four below the part, at $\pm45^\circ$ elevation and at azimuths of $45^\circ$, $135^\circ$, $225^\circ$, and $315^\circ$. As a result, the faces of a part and its internal features that face upward or downward (for example, recesses, counterbores, and pockets) are visible at an oblique angle in at least one view unless other geometry occludes them. The BenchCAD implementation instead uses the four diagonal cameras of the benchmark. With either layout, the views of the candidate are compared with the corresponding views of the reference without registration. In addition, the object masks are cropped to their bounding boxes and rescaled to a common frame before they are compared ($256^2$ masks from $400^2$ renders in our configuration). The per-view metrics defined below therefore measure shape and relative proportion rather than absolute scale or position in the image.

The candidate and the reference are rendered in the same pose only if the candidate is modeled in the coordinate frame of the reference. On BenchCAD, the prompts state the positions of the cameras, and, in up-axis selection, the initial solid is rotated to the up-axis for which its renders best match the reference views. The OpenSCAD implementations do not align the orientation of the generated part with that of the reference. The prompts of the generation stage do not state the camera directions, the NopSCADlib descriptions give dimensions without axes, and only the ABC descriptions give the extents of the reference along the $x$, $y$, and $z$ axes. On these benchmarks, a generated part with the correct shape but a different orientation therefore receives a low average score. Up-axis selection is part of the BenchCAD implementation only. On the OpenSCAD benchmarks, the unified scorer aligns the rotation of the generated part before scoring (\secref{subsec:metrics}), so a misoriented part is not penalized in the reported 3D metrics, but its average score in the loop is low. We compared the parts generated by the initial programs with their references under the 24 axis-aligned rotations, by Chamfer distance, and found that 2 of the 29 NopSCADlib parts and 4 of the 30 ABC parts of the ablation samples are rotated relative to the reference (3 and 8 further parts differ too much in shape to decide). The mean initial average score of the rotated parts (0.44 and 0.43) is lower than that of the parts in the orientation of the reference (0.56 and 0.59).

Silhouette overlap alone, the traditional choice~\citep{chen2003lfd,kato2018n3mr}, is insensitive to errors in features that lie inside the outline of a part, such as holes and pockets. We therefore add edge and appearance metrics to detect these errors. We compute the following three deterministic metrics in $[0,1]$ for each pair of views $(v^{\mathrm{gt}}_i, v^{c}_i)$ of the reference and a candidate $c$:

\begin{itemize}
\item \textbf{Silhouette IoU} $s_i$ is the intersection over union of the binarized object masks. This metric measures global shape and proportions.
\item \textbf{Edge IoU} $e_i$ is the IoU of dilated edge maps. This metric is sensitive to internal features that do not change the outline, such as holes, slots, and steps.
\item \textbf{Appearance} $a_i$ is the structural similarity (SSIM)~\citep{wang2004ssim} over the masked region, mapped to $[0,1]$. This metric is sensitive to surface relief and shading. Learned perceptual image patch similarity (LPIPS)~\citep{zhang2018lpips} can be selected instead through a configuration option.
\end{itemize}

\begin{figure*}[t!]
    \centering
    \includegraphics[width=\textwidth]{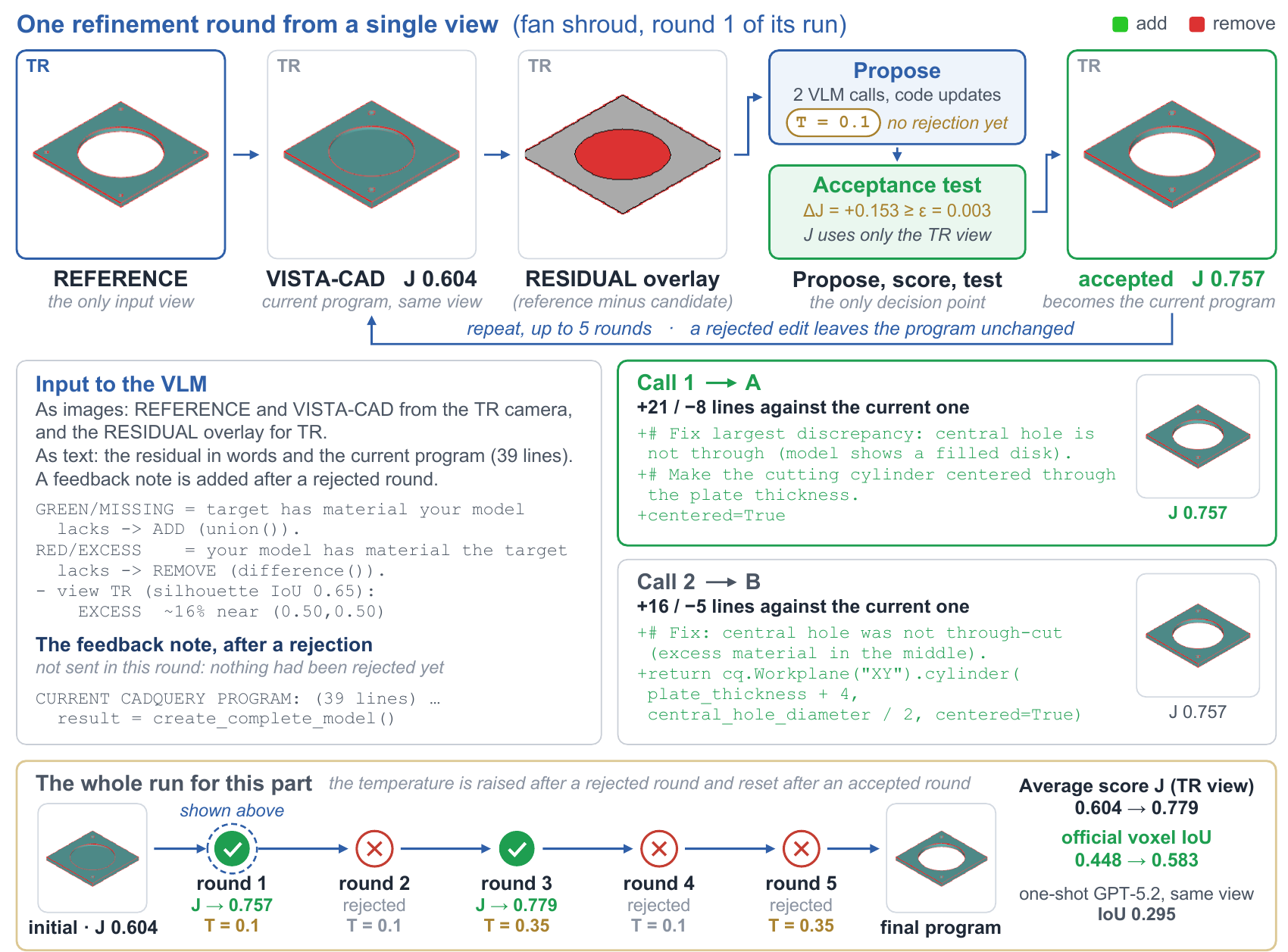}
    \caption{A refinement round with a single input view (BenchCAD fan shroud, round 1 of 5, GPT-5.2 configuration). TR denotes the top-right image of the benchmark's $2{\times}2$ input, the only input to the stages. $T$ denotes the proposer's sampling temperature. The initial program cuts a pocket where the reference has a central through-hole, and the residual overlay marks in red the material left in place by the pocket. The proposals in this round change the hole cutters from cylinders that start at the workplane to cylinders centered on it, so that the cuts pass through the plate. The average score $J$ rises from 0.604 to 0.757. The better of the two proposals is accepted, because the increase in $J$, $\Delta J$, exceeds the margin $\varepsilon$ of the acceptance test. The bottom strip shows the complete run. Over the run, $J$ rises from 0.604 to 0.779 on the TR view and from 0.591 to 0.777 on the three views that are withheld from the loop. The official voxel IoU rises from 0.448 to 0.592 in round 1. The edit accepted in round 3 raises $J$ but lowers the IoU to 0.583. For comparison, one-shot GPT-5.2 scores 0.295 from the same view.}
    \label{fig:singleview}
\end{figure*}

\subsection{Deterministic judge and VLM-based variants}
\label{subsec:judges}

A \emph{judge} maps the views of the reference and the views of a candidate to a score in $[0,1]$. The \emph{deterministic judge} of \vista computes the average score $J$ as a fixed weighted sum of the three per-view metrics, averaged over the $m$ views:
\begin{equation}
J \;=\; \frac{1}{m}\sum_{i=1}^{m} J_i,
\qquad
J_i \;=\; w_s\, s_i + w_e\, e_i + w_a\, a_i,
\label{eq:judge}
\end{equation}
where the silhouette term has the largest weight. The weights sum to one. The deterministic judge computes its score only from the per-view metrics, so identical inputs always receive identical scores. A VLM-as-a-judge, in contrast, returns the verdict of a learned model.

We use two optional variants of the acceptance criterion, which give a VLM increasing control over acceptance. In the first variant, the average score is combined with the output of a VLM \emph{feature verifier}. The per-view metrics measure the presence of the correct features only indirectly, so the verifier adds a semantic check of these features. The verifier is asked only to count the discrete machined features that are visible in the views of the reference and the candidate and to return the fraction $f_{\mathrm{match}}$ of features that match. The counted features are through-holes, blind holes, slots, pockets, bosses, and steps. We restrict the verifier to counting because counting is a narrower task than rating overall similarity and gives a result that is easier to verify. VLMs, however, miscount simple shapes~\citep{rahmanzadehgervi2024blind} and compare quantities across image pairs poorly~\citep{kil2024compbench}, so the weight of the verifier is limited by construction. The combined score is $J^{\mathrm{ver}} = (1-\lambda)\,J + \lambda\, f_{\mathrm{match}}$ with $\lambda$ fixed at one quarter, or $J$ alone if the verifier call fails. The per-view condition is still evaluated on the per-view scores $J_i$.

The second variant replaces the deterministic judge with a VLM \emph{comparator} that rates the overall similarity of the reference views and the candidate views. The VLM comparator corresponds to the VLM-as-a-judge used in free-form VLM self-correction. We include the VLM comparator as the case in which the VLM has the most control over acceptance. The VLM comparator returns a single score for the whole set of views, so the per-view condition cannot be applied in this variant. The deterministic judge and the VLM variants share an interface, so we vary only the acceptance criterion and hold the rest of the loop, the benchmark parts, and the constants of the acceptance test fixed.

\subsection{Residual localization and edit proposals}
\label{subsec:proposer}

The average score does not indicate the locations of the errors, so \vista also localizes them for the VLM proposer. We compute the signed mask residuals (reference minus candidate) of the views and split them into \textsc{missing} material, which is present in the reference but absent in the candidate, and \textsc{excess} material, which is the reverse. Connected regions above a minimum area fraction are retained. The residuals are drawn as translucent overlays on the candidate renders (green for material to add and red for material to remove) and are also summarized as text. VLMs compare image pairs poorly even when the attribute to compare is named~\citep{kil2024compbench}. The overlays are therefore intended to change the VLM's task from finding visual differences without guidance to following instructions about highlighted regions. Removing the residual localization, however, does not have an effect that can be distinguished from the run-to-run variation at $n{=}30$ (\tabref{tab:abl-gate}).

The proposer is a VLM that edits the current program. The prompt of the proposer contains the reference views, the views of the part generated by the current program, the residual overlays and residual text, and the current program. The residual is computed from rendered images, so refinement remains applicable even when a text specification is not available. The proposer's prompt never contains the average score $J$. The residual text, however, reports the per-view silhouette IoU, which is a metric of the judge. After a round without an accepted edit, the prompt of the proposer does not contain information about the rejected proposals other than a brief note that they were rejected. The proposer returns a complete edited program rather than a diff, and it is constrained to make a coherent, minimal change.

In each round, $N$ proposals are sampled ($N{=}2$ in our main configuration). The part generated by each proposal is rendered and scored by the judge. The proposal with the highest score is passed to the acceptance test. After a round without an accepted edit, the sampling temperature is raised ($0.1 \rightarrow 0.35 \rightarrow 0.5$, with 0.5 as the maximum), so that the proposer generates different edits in consecutive rounds instead of repeating the same edit. This increase is called \emph{temperature escalation}. We limit the temperature to this maximum because sampling at an unconstrained temperature led to destructive edits in our measurements. The temperature is reset after a round in which an edit is accepted. A proposal that is syntactically invalid or whose part cannot be rendered is either corrected in a separate execution repair call or discarded.

\subsection{Acceptance test and stopping criteria}
\label{subsec:gate}

The best proposal of a round is accepted only if it passes the acceptance test, which requires its average score to exceed that of the current program by at least a small margin $\varepsilon$ and its per-view scores to decrease by at most a per-view tolerance $\delta$. The first condition is called the margin condition, and the second is called the per-view condition. Let $J(c)$ be the average score of the current program, $J(c')$ the score of the round's best proposal, and $J_i$ the per-view scores of \eqnref{eq:judge}. The acceptance test is then
\begin{equation}
\begin{split}
\mathrm{accept}(c') \iff\; & J(c') - J(c) \ge \varepsilon \\
{}\wedge\; & \min_i \bigl[\, J_i(c') - J_i(c) \,\bigr] \ge -\delta.
\end{split}
\label{eq:gate}
\end{equation}
The per-view condition is intended to exclude edits that appear plausible in 2D but are incorrect in 3D. Such edits are likely to raise the average score while lowering the score of a view by more than $\delta$ and are observed in practice. Edits that raise the average score by only a negligible amount fail the margin condition. \figref{fig:singleview} shows a round in which an edit is accepted and the complete run of a BenchCAD part with a single input view.

The loop runs at most $K{=}5$ rounds and stops early when the score reaches a stop threshold, when the proposals of a round do not generate a part that can be rendered, or when consecutive rejected proposals receive the same score. Refinement is also skipped when the initial score already reaches a skip threshold. Within a run, an accepted edit raises $J$, and a round without an accepted edit leaves the current program unchanged, so $J$ does not decrease across rounds. The final program, however, is not necessarily the program with the highest average score among the programs whose parts were rendered during the run, because proposals that have a higher average score but lower the score of a view by more than $\delta$ fail the per-view condition.

The average score is a 2D proxy for 3D fidelity and can change in the opposite direction from the 3D metrics in individual rounds. The loop increases $J$, whereas we report aligned 3D metrics that are computed afterwards by the unified scorer. The only 3D quantities computed during a run are called the \emph{diagnostic gauge}. In each round, \vista exports the part generated by the current program as a mesh and computes a coarse voxel IoU and a Chamfer distance with respect to the reference mesh. These values are written only to the audit trail, the log that is kept for each sample, and are used only in the analysis of the run. The audit trail records rounds in which the average score rises while the diagnostic gauge falls. We therefore set the acceptance test conservatively ($\varepsilon$, $\delta$) and evaluate the choice of acceptance criterion by the final 3D results.

\section{Benchmarks and Evaluation Protocol}
\label{sec:setup}

We fix the part list of a benchmark before the refinement variants are run and score the methods that we run on the benchmark with its scorer on the same part identifiers.

\subsection{Benchmarks}

\textbf{NopSCADlib.} The primary evaluation covers the entire renderable NopSCADlib mechanical library~\citep{nopscadlib}. The library contains 485 renderable cataloged components in 53 part families. The reference geometry of a component is taken from the catalog, its text prompt consists of the part name and description, and its reference views are rendered from our eight cameras. \craft's retrieval of components from this library is disabled in our runs. The loop-component ablations use a fixed subsample of 30 components, because running many configuration variants on the full library is not tractable within our API budget. The subsample consists of the alphabetically first component of each of the alphabetically first 30 part families.

\textbf{ABC.} We use ABC~\citep{koch2019abc} as the second OpenSCAD benchmark to test the system on parts outside the NopSCADlib library. We evaluate the methods on the same 100 ABC parts. The methods are scored on fewer than 100 parts, because executing a generated program does not always result in geometry that can be scored. The reference views are rendered from the same eight cameras as for NopSCADlib. The methods are given the same part description, which ends with the extents of the reference rounded to one decimal place in the units of the reference file. The generation stage is additionally given the extents to two decimal places, their aspect ratios, and the convex-hull ratio of the reference. The program generated by the generation stage is wrapped in a per-axis scale transform that maps the extents of its mesh onto those of the reference if a ratio of the corresponding sorted extents differs from one by more than 15\%. This rescaling was applied to 83 of the 100 programs before refinement. The first 30 parts, sorted by identifier, are the corresponding ablation subsample.

\textbf{BenchCAD Vision2Code.} We use the Vision2Code task of BenchCAD~\citep{benchcad2026} to evaluate image-to-CadQuery generation in a second CAD language and to compare \vista with the entries of an externally re-graded leaderboard. The input is a $2{\times}2$ composite PNG image of four diagonal orthographic views, and the output is CadQuery code. The official score is the $64^3$ voxel IoU between the solid generated by the executed program and the reference solid after the solids are normalized. Parts whose programs fail to execute receive a score of zero. The reported \emph{IoU-score} is therefore the mean IoU over the parts whose programs execute, multiplied by the execution rate (the fraction of parts whose programs execute). We evaluate the methods on a stratified sample with one part per part family ($n{=}106$, seed 42). We use this stratified sample because it covers the part families and because the methods that we run are compared on the same parts. We report the published leaderboard, which uses the official split, as context for the results on the stratified sample (\tabref{tab:benchcad}).

\subsection{Evaluation metrics}
\label{subsec:metrics}

On the OpenSCAD benchmarks, the reported metrics are computed by the \emph{unified scorer}, which is independent of the evaluated methods and is applied in the same way to the exported meshes of every method. BenchCAD results are instead computed with the benchmark's official scorer, so that the results can be compared with the leaderboard. The official scorer normalizes the solids and computes the voxel IoU at $64^3$.

\textbf{Aligned voxel IoU at $128^3$.} The generated mesh and the reference mesh are centered at their centroids, scaled to the unit sphere, and aligned by principal component analysis (PCA). Iterative closest point (ICP) refinement~\citep{besl1992icp} is then run from each of the 24 rotations of the cube, and the rotation with the lowest Chamfer distance is retained. The surfaces are then densely sampled, rasterized into a $128^3$ grid, morphologically closed and filled to obtain solids, dilated by one voxel as a tolerance, and intersected.

This protocol replaces an earlier protocol that assigned some thin parts an IoU of zero. The earlier protocol used a $64^3$ grid and 24 rotations, without ICP refinement. For example, the IoU of a thin box section from the benchmarks changes from 0.000 under the earlier protocol to 0.866 under the corrected protocol, with a Chamfer distance (CD) of 0.013. The IoU of a thin light strip changes from 0.000 to 0.212 (CD 0.046), and the IoU of an antenna changes from 0.514 to 0.757 (CD 0.019). The IoU of a thick seven-segment display, in contrast, changes little (0.692 under the earlier protocol and 0.655 under the corrected protocol). Under the corrected protocol, IoU on thin geometry is therefore consistent with CD instead of falling to zero.

\textbf{Chamfer distance.} CD is the mean nearest-neighbor distance between points sampled densely ($10{,}000$ points) on the generated and reference surfaces after the same alignment as for the voxel IoU~\citep{fan2017pointset}. Lower values are better.

\textbf{Editability.} We measure editability by the number of exposed parameters of a program, as in the evaluation of \craft~\citep{rafi2026craft}. An exposed parameter is a variable that is assigned a numeric value, such as \texttt{OD = 22;}. Unlike the evaluation of \craft, ours also counts numeric default arguments of modules, such as \texttt{module bearing(OD = 22)}, because the one-shot baselines often declare their parameters in this form. A numeric literal in a geometry call, such as \texttt{cylinder(d = 22)}, is not counted, and neither is an assignment of an expression, such as \texttt{r = OD/2;}. A variable is counted whether or not the geometry references it. The prompts of the one-shot baselines do not ask for parametric code.

\textbf{Success and execution rate.} The success rate, which is called the execution rate on BenchCAD, is the fraction of samples whose final program, when executed, generates a valid, non-empty mesh (OpenSCAD) or a valid solid (CadQuery).

\textbf{Paired statistics.} The comparisons with baselines that we run ourselves are paired on the same parts. We call a paired difference established, or significant, when it passes an interval test on the mean difference and a two-sided sign test.

\subsection{Baselines and system configurations}

The baselines that we run generate a program in one shot. On the OpenSCAD benchmarks, the baselines are GPT-5.2 and GPT-4o~\citep{openai2024gpt4o}, whose input is only the text description of a part and which generate a program with a single API call, without planning, retrieval, feedback, or recovery. On BenchCAD, the baselines are GPT-4o, o3~\citep{openai2025o3card}, GPT-5.3 Instant~\citep{openai2026gpt53instantcard}, and GPT-5.6~Sol~\citep{openai2026gpt56card}. These baselines are run through the benchmark's unmodified official harness on the same parts as \vista. One-shot GPT-5.2 is run through the same harness only for the 30 parts of the single-view study. Results for models from other vendors, including Gemini and Claude, are taken from the benchmark's published, re-graded leaderboard.

\vista is evaluated as the complete system, which consists of structured generation followed by the refinement loop. On NopSCADlib, the generation stage uses the multimodal mode of \craft, so its input includes rendered views of the reference in addition to the text description. The loop is configured with the average score $J$ as the acceptance criterion, at most $K{=}5$ rounds, and two proposals per round, of which the better is passed to the acceptance test. GPT-5.2 is the default backbone, which is the model used for the reasoning stages and for the proposer. On BenchCAD, we also evaluate a configuration of the full system with GPT-5.6~Sol as the backbone, while GPT-4o remains the model used for the compilation stages. We use this configuration to measure the increment from the refinement loop with a stronger backbone. The main tables report the results of the generation stage alongside those of the full system.

\section{Results}
\label{sec:results}

\begin{figure*}[t!]
    \centering
    \includegraphics[width=0.75\linewidth]{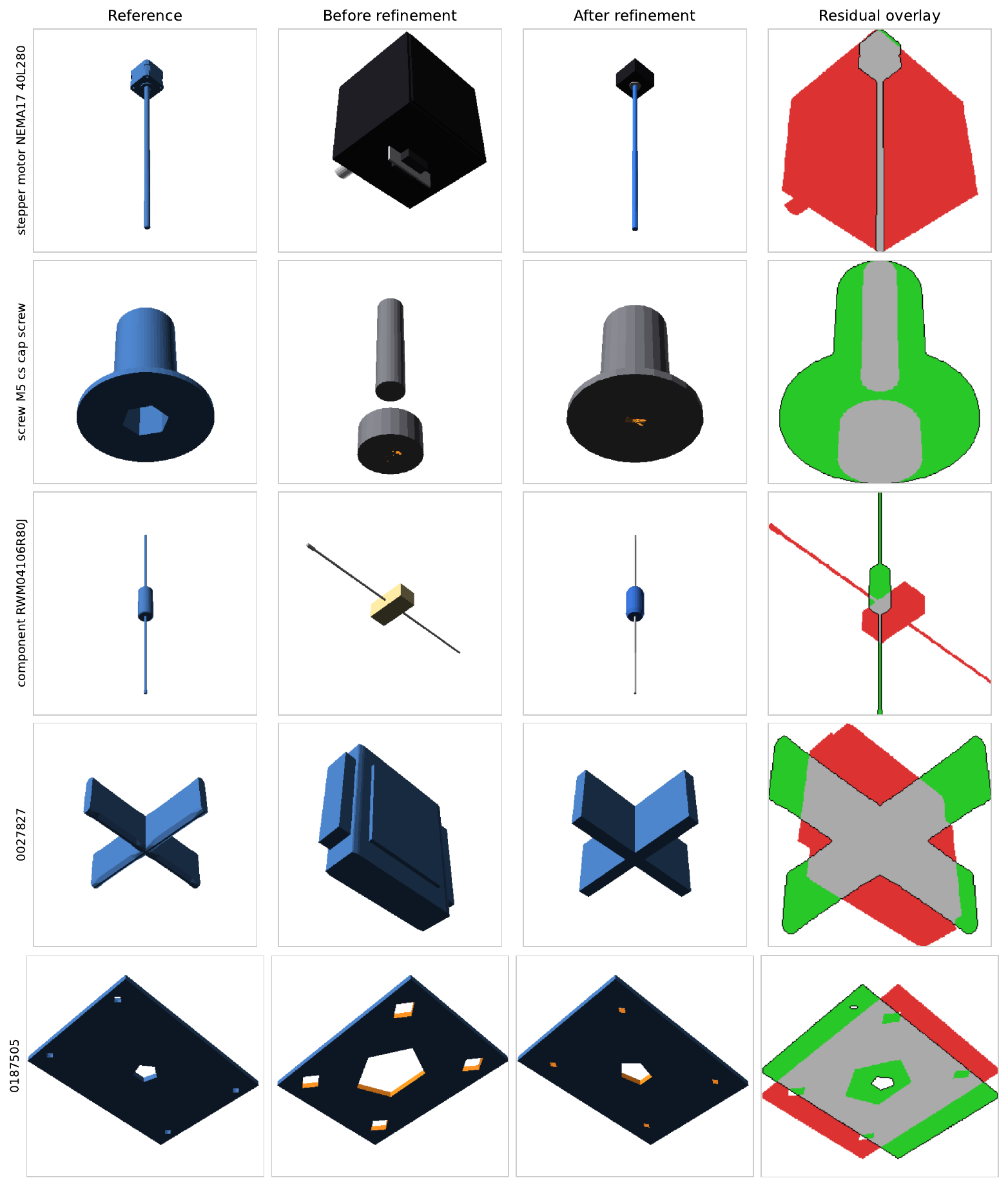}
    \caption{Refinement of three NopSCADlib parts and two ABC parts, each shown from the viewpoint with the largest accepted change. The columns show, from left to right, the reference, the part generated by the initial program, the part generated by the final program, and the first-round residual overlay. In the overlay, green marks missing material and red marks excess material. The rows are ordered by 3D gain. The parts shown have been selected as the best cases of the loop.}
    \label{fig:beforeafter}
\end{figure*}

On NopSCADlib and on ABC, \vista\ achieves a higher voxel IoU and a lower Chamfer distance than the one-shot baselines, whose input is only the text description of a part (\tabref{tab:nopscad} and \tabref{tab:abc}). On NopSCADlib, the margin of \vista\ over one-shot GPT-5.2 ($+0.128$ in IoU, 95\% confidence interval (CI) $[+0.104,\allowbreak +0.153]$, 295 parts better and 157 worse) and the increment of refinement over the generation stage ($+0.086$, $[+0.070,\allowbreak +0.102]$, 285 better and 88 worse) are established. The increment of the generation stage over one-shot GPT-5.2 ($+0.042$, $[+0.019,\allowbreak +0.065]$) passes the interval test but not the sign test (233 better and 201 worse, $p{=}0.14$). The refinement increment on the 30-part ablation subsample is nearly the same as on the full library. The accepted edits in \figref{fig:beforeafter}, which are the best cases of the loop, correct large errors in proportion, component geometry, and feature topology and placement rather than add fine detail. On ABC, in contrast, the margin is already present after the generation stage and does not change significantly with refinement.

The programs generated by the generation stage and by \vista\ also expose more parameters than those of the one-shot baselines on NopSCADlib and ABC. Refinement adds parameters to the initial programs, on average 2.46 per program on NopSCADlib and 1.36 on ABC. On the 30-part ablation subsample, the added parameters are named values for features added or changed by the proposer, such as the height of a collar or the depth of a rib, and 43 of the 44 added parameters are referenced in geometry calls.

\begin{table}[t!]
\centering
\caption{Results on the full NopSCADlib library ($n{=}485$). The methods are scored by the same unified scorer, which reports the aligned voxel IoU at $128^3$ and the Chamfer distance (CD). Param.\ is the number of exposed parameters of a program, and Succ.\ is the success rate. The column $n$ gives the number of scored parts out of the total. IoU, CD, and Param.\ are means over the $n$ scored parts, and failed parts are counted only in the success rate. The best value in each column is shown in bold.}
\label{tab:nopscad}
\small
\setlength{\tabcolsep}{3.4pt}
\resizebox{\columnwidth}{!}{%
\begin{tabular}{lccccc}
\toprule
Method & $n$ & CD$\downarrow$ & IoU$\uparrow$ & Param.$\uparrow$ & Succ. \\
\midrule
GPT-5.2 (one-shot)          & 482/485 & 0.0746 & 0.4387 & 7.04 & 0.994 \\
GPT-4o (one-shot)           & 421/485 & 0.0829 & 0.4237 & 0.62 & 0.868 \\
\midrule
Generation stage          & 484/485 & 0.0615 & 0.4798 & 13.99 & \textbf{0.998} \\
\vista\ (full system)     & 482/485 & \textbf{0.0429} & \textbf{0.5656} & \textbf{16.45} & 0.994 \\
\bottomrule
\end{tabular}}
\end{table}

\begin{table}[t!]
\centering
\caption{Results on ABC-100 ($n{=}100$). The methods are scored by the unified scorer, which reports the aligned voxel IoU at $128^3$ and the Chamfer distance (CD). Param.\ is the number of exposed parameters of a program, and Succ.\ is the success rate. The column $n$ gives the number of scored parts out of the total, and IoU, CD, and Param.\ are means over the scored parts. The best value in each column is shown in bold.}
\label{tab:abc}
\small
\setlength{\tabcolsep}{3.4pt}
\resizebox{\columnwidth}{!}{%
\begin{tabular}{lccccc}
\toprule
Method & $n$ & CD$\downarrow$ & IoU$\uparrow$ & Param.$\uparrow$ & Succ. \\
\midrule
GPT-5.2 (one-shot)          & 94/100 & 0.0921 & 0.2829 & 10.52 & 0.94 \\
GPT-4o (one-shot)           & 83/100 & 0.0948 & 0.2855 & 0.63 & 0.83 \\
\midrule
Generation stage          & 98/100 & \textbf{0.0629} & \textbf{0.4279} & 14.72 & \textbf{0.98} \\
\vista\ (full system)     & 98/100 & 0.0640 & 0.4174 & \textbf{16.08} & \textbf{0.98} \\
\bottomrule
\end{tabular}}
\end{table}

\begin{figure*}[t!]
\centering
\includegraphics[width=0.75\linewidth]{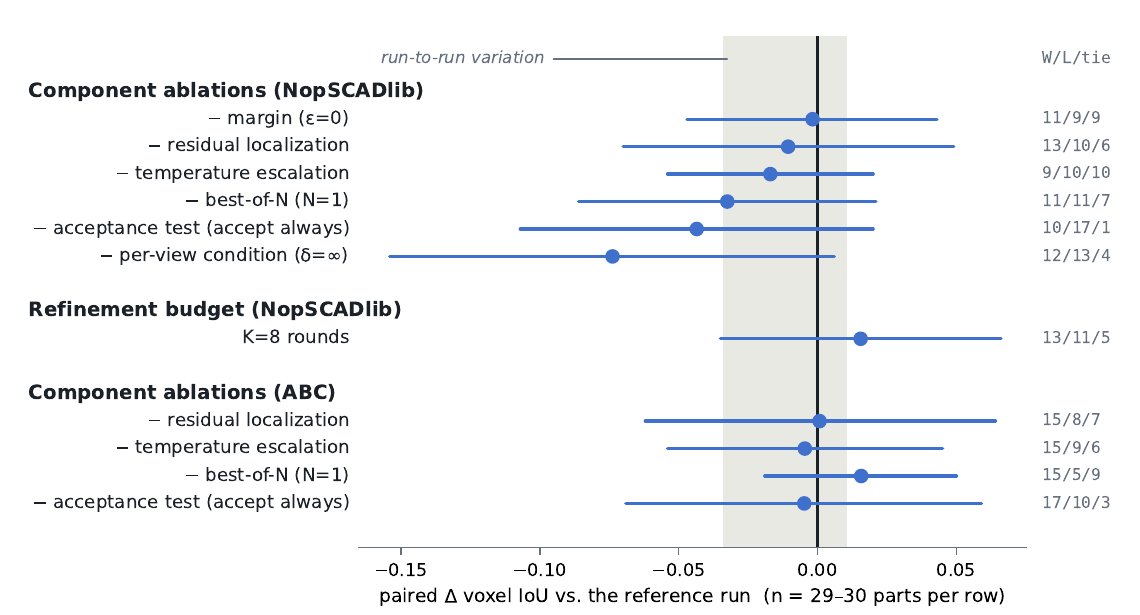}
\caption{Paired per-part effects of the component ablations and of the changes in the budget parameters $K$ and $N$ on NopSCADlib and ABC. Each variant is compared with the reference run of the deployed configuration on the same benchmark and on identical samples. Dots mark the mean per-part difference in voxel IoU, and horizontal lines mark the 95\% confidence interval. W/L/tie gives the numbers of parts that improve, become worse, or remain within $\pm 0.005$ of the reference. The gray band spans the mean effects of the three repeated runs of the reference configuration.}
\label{fig:paired}
\end{figure*}

The three metrics of the deterministic judge are computed from the same rendered views, so we compare their combination with each metric alone and with the VLM comparator as the acceptance criterion. For this study, we run the complete loop again on NopSCADlib and ABC with each of six acceptance criteria and hold everything else fixed (\tabref{tab:abl-judge}). The per-view condition follows the criterion. The VLM comparator returns one score for the whole set of views, so the per-view condition cannot be applied in this variant. In the edge-only and appearance-only variants, the per-view condition is evaluated on that variant's own metric. On NopSCADlib, refinement with the average score as its acceptance criterion reaches the highest IoU. Refinement with the VLM comparator as its acceptance criterion reaches the lowest IoU, 0.043 lower than with the average score (95\% CI $[-0.056,\allowbreak -0.031]$). This loss is attributable to both the criterion and the missing per-view condition, whose effects the study cannot separate. The IoU reached with silhouette IoU alone as the acceptance criterion is statistically indistinguishable from that reached with the average score. Refinement with edge IoU alone or with appearance alone reaches a significantly lower IoU than refinement with the average score. On ABC, the choice of acceptance criterion does not have a significant effect, which is consistent with the absence of a refinement gain on this benchmark. The VLM comparator also appears to overstate the quality of the edits accepted on the basis of its score, because it reports the largest increase in its own score, whereas refinement with it as the acceptance criterion reaches the smallest 3D gain. This miscalibration relative to the 3D outcome parallels the miscalibration of VLM-as-a-judge scores relative to human ratings~\citep{neuralcadedit2026}. Adding the feature verifier to the average score does not have a detectable effect on IoU. The verifier, however, approximately doubles the number of API calls, so the average score without the verifier is the deployed acceptance criterion.

\begin{table}[t!]
\centering
\caption{Results of the acceptance-criterion study at full scale. The acceptance criteria are evaluated on the 485 NopSCADlib parts and on the 100 ABC parts. ``Accepted'' is the number of NopSCADlib parts with at least one accepted edit. Only the best NopSCADlib value in each IoU and CD column is shown in bold.}
\label{tab:abl-judge}
\small
\setlength{\tabcolsep}{3.2pt}
\resizebox{\columnwidth}{!}{%
\begin{tabular}{lccccc}
\toprule
 & \multicolumn{3}{c}{NopSCADlib-485} & \multicolumn{2}{c}{ABC-100} \\
\cmidrule(lr){2-4}\cmidrule(lr){5-6}
Acceptance criterion & IoU$\uparrow$ & CD$\downarrow$ & Accepted & IoU$\uparrow$ & CD$\downarrow$ \\
\midrule
Silhouette only        & 0.5608 & 0.0430 & 299 & 0.4345 & 0.0644 \\
Edge only              & 0.5464 & 0.0454 & 369 & 0.4411 & 0.0613 \\
Appearance only        & 0.5433 & 0.0463 & 250 & 0.4240 & 0.0650 \\
VLM comparator         & 0.5222 & 0.0471 & 278 & 0.4289 & 0.0623 \\
Average score (deployed) & \textbf{0.5656} & \textbf{0.0429} & 362 & 0.4174 & 0.0640 \\
Average score + verifier & 0.5655 & 0.0432 & 386 & 0.4314 & 0.0635 \\
\bottomrule
\end{tabular}}
\end{table}

The loop-component ablations on the 30-part samples (\tabref{tab:abl-gate} and \figref{fig:paired}) must be interpreted against the run-to-run variation of the system. The reference run and three repeated runs of the reference configuration span 0.044 in mean IoU, so a difference smaller than about 0.04 at $n{=}30$ cannot be distinguished from a second run of the same system. Against this variation, removing the acceptance test and removing the per-view condition lead to the largest losses, although these effects are not established at this sample size. The ordering of the four larger component effects on NopSCADlib is robust to the choice of reference run. Without the acceptance test, an edit is accepted on almost every sample, but the final program has a lower diagnostic-gauge IoU than the initial program on one third of the samples. Removing only the per-view condition leads to the largest mean loss, although most samples are unaffected and the loss results from a few large failures. These failures are consistent with acceptance based on the average score alone. Such acceptance admits edits that appear plausible in 2D but are incorrect in 3D. On ABC, removing individual loop components has little effect.

\begin{table}[t!]
\centering
\caption{Ablation of loop components on NopSCADlib-30. ``Accepted'' is the number of samples with at least one accepted edit, and ``Reg.'' is the number of samples whose final diagnostic-gauge IoU falls more than 0.005 below that of their initial program. The STL export rate without the acceptance test is 0.933.}
\label{tab:abl-gate}
\small
\setlength{\tabcolsep}{2.2pt}
\begin{tabular}{lcccc}
\toprule
Configuration & IoU$\uparrow$ & CD$\downarrow$ & Accepted & Reg. \\
\midrule
Full \vista                   & \textbf{0.5464} & 0.0530 & 24/30 & 6/30 \\
$-$ margin ($\varepsilon{=}0$) & 0.5446 & \textbf{0.0499} & 27/30 & 4/30 \\
$-$ residual localization      & 0.5358 & 0.0500 & 22/30 & 7/30 \\
$-$ temperature escalation     & 0.5294 & 0.0525 & 22/30 & 5/30 \\
$-$ best-of-$N$ ($N{=}1$)      & 0.5139 & 0.0537 & 22/30 & 2/30 \\
$-$ acceptance test (accept always)       & 0.5011 & 0.0526 & 29/30 & 10/30 \\
$-$ per-view condition ($\delta{=}\infty$) & 0.4725 & 0.0536 & 25/30 & 7/30 \\
\bottomrule
\end{tabular}
\end{table}

On BenchCAD, the backbone model is held fixed in the main comparison (\tabref{tab:benchcad}). One-shot GPT-5.6~Sol already scores higher than the other baselines on our sample and the re-graded entries on the June 2026 leaderboard. With the same backbone, the full system still improves on one-shot generation by a paired difference of 0.182 in IoU-score (95\% CI $[+0.116,\allowbreak +0.247]$), so the margin of \vista\ cannot be attributed to weak baselines. According to the audit trails, most of this margin is attributable to the refinement loop rather than to the initial program. With GPT-5.2, the loop contributes approximately half as much as with GPT-5.6~Sol. The increments, however, are measured with slightly different loops, because the API of GPT-5.6~Sol accepts only its default sampling temperature of 1, so the proposer samples at this temperature throughout the run, regardless of temperature escalation. The configurations with GPT-5.2 reach full execution with up-axis selection and execution repair, which address failures scored as zero by this benchmark. The re-graded entries of the leaderboard, which are scored on the official split, are listed for context in \tabref{tab:benchcad}. The strongest scored 0.289 in June 2026 and 0.367 in October 2026~\citep{benchcadleaderboard}. We do not compare with the self-reported entries of the leaderboard, which have not been re-graded by the maintainers and which use other splits and evaluation conditions.

\begin{table*}[t!]
\centering
\caption{Results on BenchCAD Vision2Code. The IoU-score is the mean official voxel IoU, with parts whose programs fail to execute counted as zero. The top block lists re-graded leaderboard entries on the official split as of June 2026~\citep{benchcadleaderboard}. The bottom block reports results on the stratified sample with one part per family ($n{=}106$). In the GPT-5.6~Sol rows, GPT-5.6~Sol is used both as a one-shot baseline and as the backbone of the full system. The initial-program row reports the scores of the program selected by the deterministic judge before refinement.}
\label{tab:benchcad}
\small
\setlength{\tabcolsep}{6pt}
\begin{tabular}{llcr}
\toprule
 & Method & IoU-score$\uparrow$ & Exec.\,\% \\
\midrule
\multirow{4}{*}{\shortstack[l]{Leaderboard\\(official split)}}
 & Gemini 3.1 Pro (reasoning) & 0.289 & 81.5 \\
 & Claude Opus 4.7 (reasoning) & 0.269 & 96.5 \\
 & GPT-4o                 & 0.182 & 91.0 \\
 & GPT-5.3 (reasoning)    & 0.179 & 82.0 \\
\midrule
\multirow{7}{*}{\shortstack[l]{Same 106 parts\\(1/family, seed 42)}}
 & GPT-4o (one-shot)       & 0.099 & 59.4 \\
 & o3 (one-shot)           & 0.144 & 74.5 \\
 & GPT-5.3 Instant (one-shot) & 0.158 & 69.8 \\
 & GPT-5.6~Sol (one-shot)  & 0.426 & 97.2 \\
 & \vista\ (initial program, GPT-5.2) & 0.369 & 100.0 \\
 & \vista\ (full, GPT-5.2)      & 0.441 & 100.0 \\
 & \vista\ (full, GPT-5.6~Sol) & \textbf{0.608} & 98.1 \\
\bottomrule
\end{tabular}
\end{table*}

A designer may have fewer images of a part than the four views of the BenchCAD input. In the single-view study, the stages of \vista, including the deterministic judge, therefore use only the top-right view of the input on 30 parts (\tabref{tab:singleview}). With one view, the official score of the full system is lower than with four views, but not significantly, although at $n{=}30$ the intervals are too wide to establish equivalence. Under the official scorer, the full system with a single input view still outperforms one-shot generation from the same view with the GPT-5.2 and GPT-5.6~Sol backbones. Against one-shot GPT-5.6~Sol, however, the margin is not significant under the aligned scorer, so most of the official margin over this model appears to be attributable to differences in orientation, which are not corrected by the official scorer.

\begin{table*}[t!]
\centering
\caption{Results on BenchCAD Vision2Code with the standard four input views and with only the top-right view (TR) of the $2{\times}2$ input image, on 30 of the 106 parts of the stratified BenchCAD sample. The official IoU-score is computed by the benchmark's scorer. The aligned IoU is the voxel IoU at $128^3$ computed by the unified scorer. In these scores, parts whose programs fail to execute are counted as zero. The initial-program row reports the scores of the program selected by the deterministic judge before refinement. The best IoU in each column is shown in bold.}
\label{tab:singleview}
\small
\setlength{\tabcolsep}{5pt}
\begin{tabular}{lcccccc}
\toprule
 & \multicolumn{2}{c}{Official IoU-score$\uparrow$} & \multicolumn{2}{c}{Aligned IoU ($128^3$)$\uparrow$} & \multicolumn{2}{c}{Exec.\,\%} \\
\cmidrule(lr){2-3}\cmidrule(lr){4-5}\cmidrule(lr){6-7}
Method & 4 views & TR only & 4 views & TR only & 4 views & TR only \\
\midrule
GPT-4o (one-shot)                    & 0.106 & 0.098 & 0.312 & 0.250 & 70.0 & 66.7 \\
GPT-5.2 (one-shot)                   & 0.151\rlap{$^{a}$} & 0.110 & 0.293 & 0.239 & 53.3\rlap{$^{a}$} & 50.0 \\
\vista\ (initial program, GPT-5.2)   & 0.345 & 0.300 & 0.507 & 0.468 & 100.0 & 100.0 \\
\vista\ (full, GPT-5.2)              & 0.423 & 0.415 & 0.592 & 0.576 & 100.0 & 100.0 \\
\midrule
GPT-5.6~Sol (one-shot)               & 0.459\rlap{$^{b}$} & 0.332 & 0.635\rlap{$^{b}$} & 0.585 & 96.7\rlap{$^{b}$} & 93.3 \\
\vista\ (full, GPT-5.6~Sol)          & \textbf{0.588} & \textbf{0.526} & \textbf{0.700} & \textbf{0.630} & 100.0 & 93.3 \\
\bottomrule
\multicolumn{7}{l}{\footnotesize $^{a}$The harness stopped the program of a part (bevel gear) after a 300\,s timeout and counted the part} \\
\multicolumn{7}{l}{\footnotesize \phantom{$^{a}$}as a failure with a score of zero. The STEP file of this part, which is used for the aligned columns,} \\
\multicolumn{7}{l}{\footnotesize \phantom{$^{a}$}scores 0.535 under the official scorer. With this score, the official IoU-score would be 0.168.} \\
\multicolumn{7}{l}{\footnotesize $^{b}$The marked values are taken from a separate one-shot run on these 30 parts.} \\
\multicolumn{7}{l}{\footnotesize \phantom{$^{b}$}The one-shot run on all 106 parts scores 0.384 on these 30 parts.} \\
\end{tabular}
\end{table*}

\section{Discussion}
\label{sec:discussion}

The design of \vista follows from our preliminary studies, which suggest that a VLM is an unreliable evaluator of its own edits. These studies are small, so we treat them as motivation and rely on the acceptance-criterion study for evidence. The results of that study agree with those of the preliminary studies in that refinement on NopSCADlib reaches its highest IoU with the average score of the deterministic judge as the acceptance criterion.

The deterministic judge, although a better acceptance criterion than a VLM, still compares rendered images rather than 3D geometry. The loop therefore optimizes a 2D image-space proxy of a 3D objective and can lower 3D accuracy through edits that improve this proxy. A blog post by the BenchCAD maintainers reports a similar discrepancy between the image-based score and 3D accuracy when a frontier model refines its own parts on BenchCAD~\citep{benchcad2dproxy2026}. The post also reports that misaligning three of the four input views by $15^\circ$ lowers the 3D score from 0.786 to 0.722, a result that supports our use of fixed cameras. Fixed cameras and per-view metrics are intended to make the average score agree more closely with 3D accuracy, but cannot make it agree perfectly, because only 2D images of the reference are available.

The full system costs approximately an order of magnitude more per BenchCAD part than a one-shot call of its backbone model. The configuration with the GPT-5.6~Sol backbone costs at most \$0.69 per part, compared with approximately \$0.05 for a one-shot call of that model, at the July 2026 list prices~\citep{openaipricingjul2026}. For this additional cost, the full system reaches an IoU-score 43\% higher than that of the one-shot call, a trade-off that can be adjusted in steps through the budget parameters $K$ and $N$.

\vista could also be used to train a learned proposer. CADReasoner has shown that refinement conditioned on discrepancies between the generated part and the reference can be learned~\citep{cadreasoner2026}. The audit trail, which records the overlays, the proposals, the acceptance decisions, and the changes in the average score, could provide trajectory data for such training. The average score of the deterministic judge could also be used as a verifiable reward for post-training with reinforcement learning~\citep{lambert2024tulu3,cadcoder2025}. We consider a small learned proposer combined with the deterministic acceptance test to be a promising direction for future work.

\subsection{Limitations}
\label{subsec:limitations}

The deterministic judge compares the parts only through rendered views. It therefore requires the reference either as geometry that can be rendered or as views from known cameras, and it cannot assess internal features hidden from these views, such as enclosed voids. Photographs and sketches could still be used as references, provided that they are first registered to the rendering cameras.

The loop only refines the initial program and is therefore unlikely to repair an incorrect topology within the round budget. Its edits are also confined to OpenSCAD and CadQuery, which lack the feature history of industrial CAD systems~\citep{bettig2011constraint,fusion360gallery2021}. Regenerating the sections of a program that generate incorrect topology, and editing feature-based programs that generate boundary representation (B-Rep) models~\citep{requicha1980solids}, would address these limits.

Finally, the evaluation does not isolate the contributions of the individual components or of the inputs. The component ablations use only 30 parts per benchmark, too few to establish their effects. On the OpenSCAD benchmarks, the input to \vista also includes rendered views of the reference, whereas the input to the one-shot baselines is only the text description. Larger ablations, one-shot baselines given the rendered views, and a compute-matched baseline that selects among $N$ one-shot programs with the deterministic judge would make it possible to separate these contributions.

\section{Conclusions}
\label{sec:conclusion}

We presented \vista, a parametric CAD generation system with an iterative refinement loop. The system is based on the premise that VLMs are useful for proposing edits but unreliable for judging them. In \vista, the reference and the candidate part are rendered from the same cameras, so that a candidate view is taken from the same direction as the corresponding reference view. Edits are sampled by a VLM proposer, which is guided by residual overlays that mark the locations of errors, and are evaluated by a deterministic judge that combines silhouette, edge, and appearance metrics. An edit is accepted only if it passes an acceptance test, which requires the average score to improve and the per-view scores to decrease by at most a tolerance, so that accepted edits never lower the average score. On the OpenSCAD benchmarks, the full system exceeds the strongest one-shot baselines in voxel IoU, and on BenchCAD it reaches an IoU-score 43\% higher than that of one-shot generation with the same backbone model. These results suggest that edits proposed by a VLM improve CAD geometry when they must pass a deterministic acceptance test on rendered views, and that the size of the improvement depends on how informative the metrics of the deterministic judge are for a given part shape. More broadly, LLMs and VLMs appear to be most useful in CAD generation as proposers of program edits, with the decision to accept an edit left to a deterministic test on the generated geometry.

\section*{CRediT authorship contribution statement}
\textbf{Mohammed Musthafa Rafi:} Conceptualization, Methodology, Software, Investigation, Data curation, Visualization, Writing -- original draft.
\textbf{Aditya Balu:} Conceptualization, Methodology, Writing -- review \& editing.
\textbf{Adarsh Krishnamurthy:} Conceptualization, Resources, Supervision, Writing -- review \& editing, Funding acquisition.

\section*{Declaration of competing interest}
The authors declare that they have no known competing financial interests or personal relationships that could have appeared to influence the work reported in this paper.

\section*{Data availability}
Code, generated programs, per-sample audit files, and evaluation scripts are available at \href{https://github.com/idealab-isu/VISTA-CAD}{\nolinkurl{github.com/idealab-isu/VISTA-CAD}}. BenchCAD data are available from the benchmark authors~\citep{benchcad2026}.

\section*{Acknowledgments}
This work was supported in part by the National Science Foundation under grant number CMMI-2332264. The authors thank the Iowa State University research computing team. Computations were performed on the Nova high-performance computing cluster at Iowa State University.

\section*{Declaration of generative AI and AI-assisted technologies in the manuscript preparation process}
During the preparation of this work the authors used LLM-based tools to refine language and typeset drafts. After using these tools, the authors reviewed and edited the content as needed and take full responsibility for the content of the published article.

\bibliographystyle{elsarticle-num-names}
\bibliography{Refs}

\clearpage
\setcounter{page}{1}
\renewcommand{\thepage}{S\arabic{page}}
\twocolumn[{\begin{center}
{\Large\bfseries Supplementary Material}\\[0.6em]
{\large \vista: Vision-Informed Structured Text-to-Parametric CAD with Deterministic Verification}
\end{center}\vspace{1em}}]
\addcontentsline{toc}{section}{Supplementary Material}

\appendix
\counterwithin*{figure}{section}
\counterwithin*{table}{section}

\section{Implementation and configuration}
\label{app:impl}

\subsection{Implementations in two CAD languages}
\label{subsec:languages}

The refinement method of Sections~\ref{subsec:views}--\ref{subsec:gate} is not specific to OpenSCAD. The loop requires only (i)~an executor that converts a program into geometry, (ii)~a renderer with controllable cameras, and (iii)~a proposer prompt for the target language. The implementations in OpenSCAD and in CadQuery described below illustrate that the method can be implemented in more than one CAD language.

\textbf{OpenSCAD} (NopSCADlib, ABC). In the OpenSCAD implementation, programs are executed with the OpenSCAD command-line interface, views are rendered from the eight oblique cameras, and the mesh for the final scoring is taken from an STL export. In a compatibility step, the function and module definitions that are nested inside transform blocks are also moved to the top level. This compatibility step preserves the meaning of the programs and allows the older OpenSCAD binaries on the compute cluster to parse the baseline programs. We verified on 120 valid OpenSCAD programs that the compatibility step leaves the geometry unchanged.

\textbf{CadQuery}~\citep{cadquery} (BenchCAD Vision2Code). For CadQuery, the IR-to-code compiler of \craft is adapted with a description of the CadQuery API in the prompt and a normalizer for keyword arguments. The parts generated by candidate programs are exported to STEP with the evaluation code of BenchCAD and rendered with the four diagonal cameras of the benchmark. The deterministic judge therefore compares the candidates with the $2{\times}2$ input image of the benchmark under identical viewing conditions. Programs that fail to execute are passed to execution repair inside the loop. The reference views are the four quadrants of the benchmark's $2{\times}2$ input image, which is rendered once from the reference STEP file by the benchmark's code and is the input to the methods, including the one-shot baselines. Inside the loop, the reference geometry is used only to compute the diagnostic gauge (\secref{subsec:gate}), which does not affect the acceptance decisions.

In two further steps, which are specific to BenchCAD, the choice is made by the deterministic judge rather than by an LLM. In \emph{judge-selected initialization}, the program generated through the IR and a program generated directly from an engineered prompt are executed, their parts are rendered, and the program whose part receives the higher average score becomes the initial program. In \emph{up-axis selection}, the initial solid is rendered with each of its three possible up-axes and is retained in the orientation whose renders receive the highest average score. This step is required because a part with the correct shape that is modeled on an incorrect base plane receives an official voxel IoU near zero. Up-axis selection requires three renders and does not require API calls.

\subsection{Configuration and statistical procedure}
\label{subsec:config}

For each paired comparison, we report the mean per-part difference, its 95\% confidence interval, and the numbers of parts whose score improves and whose score decreases. On NopSCADlib and ABC, the interval is the mean $\pm1.96$ standard errors, with differences within $\pm0.005$ counted as ties. On BenchCAD, the interval is a percentile bootstrap interval~\citep{efron1993bootstrap} with 10{,}000 resamples; differences within $10^{-4}$ count as ties. The counts of improvements and regressions are tested with a two-sided exact sign test~\citep{dixon1946sign} on the parts whose differences are not ties. We call a difference significant, or established, when it meets two conditions. First, its mean is at least two standard errors from zero (NopSCADlib and ABC) or its bootstrap interval excludes zero (BenchCAD). This condition is called the interval test. Second, the sign test gives $p<0.05$. We do not correct for multiple comparisons. A Holm correction of the sign-test $p$-values of the five comparisons in the acceptance-criterion study (\tabref{tab:abl-judge}) leaves the significance of these comparisons unchanged.

The runs use the same models and loop parameters unless stated otherwise. The proposer and the VLM feature verifier use GPT-5.2, whereas execution repair uses GPT-4o. Within \craft, the stages that require extensive reasoning also use GPT-5.2, whereas the stages that compile the IR into a CAD program use the faster GPT-4o~\citep{openai2024gpt4o}. The loop runs at most $K{=}5$ rounds with $N{=}2$ proposals per round. The acceptance test uses a margin of $\varepsilon{=}0.003$ and a per-view tolerance of $\delta{=}0.06$ (\eqnref{eq:gate}). Refinement is skipped when the initial average score reaches the skip threshold of $0.90$ and is stopped when the score reaches the stop threshold of $0.99$. After a round without an accepted edit, the sampling temperature is raised from $0.1$ to $0.35$ and then to $0.5$. Renders and masks have $400^2$ and $256^2$ pixels, respectively. The weights are $(w_s,w_e,w_a){=}(0.5,0.3,0.2)$ for the judge (\eqnref{eq:judge}) and $\lambda{=}0.25$ for the verifier. The parameters are set through environment variables and are recorded for each sample in an audit trail to support replication. Interrupted runs can also be resumed from the audit trail without repeating completed work.

\section{Refinement runs and example outputs}
\label{app:runs}

\subsection{Refinement dynamics and a worked example}
\label{subsec:casestudy}

For most parts, at least one edit is accepted, with most of the improvement occurring in the early rounds. On the full NopSCADlib library, at least one edit passes the acceptance test on 74.6\% of the parts (362 of 485) with the deployed acceptance criterion and on 79.6\% (386 of 485) with the feature verifier added. According to the audit files, the runs on the remaining parts end without an accepted edit, either because the initial program already has an average score at or near the maximum or because the proposals fail the acceptance test. The mean of the average scores of the parts in the NopSCADlib ablation sample rises from 0.515 to 0.605 with the deployed acceptance criterion. The mean of the combined scores $J^{\mathrm{ver}}$ of the parts in the ABC ablation sample rises from 0.487 to 0.596 with the feature verifier added. The Chamfer distance computed by the diagnostic gauge also decreases (from 0.0615 to 0.0532 on NopSCADlib). In later rounds, the proposer increasingly generates exploratory proposals that fail the acceptance test. The concentration of the gains in the early rounds is consistent with the results reported for Self-Refine, in which most gains occur in the first iterations~\citep{madaan2023selfrefine}. The failure of exploratory proposals in later rounds motivates the rule by which the loop stops early when consecutive proposals that fail the acceptance test receive the same score (\secref{subsec:gate}).

The worked example in \tabref{tab:casestudy} shows a proposal whose combined score exceeds that of the current program but that fails the per-view condition. The part is an E3D-style hot end whose program is refined with the feature verifier added to the average score. The edited program of round 1 is accepted (combined score $+0.050$, without a decrease in the per-view scores) and becomes the final program. The proposal in round 3 has the highest score in the run (0.604), but it fails the acceptance test because the decrease of 0.067 in the score of a view exceeds the per-view tolerance $\delta{=}0.06$. For this part, the voxel IoU rises from 0.222 to 0.381, the highest value among the methods, whereas the CD remains almost unchanged (0.071 to 0.073). The changes in these metrics differ because voxel IoU measures volume overlap and CD measures surface distance. In this audit trail, the changes in the combined score and in the diagnostic-gauge IoU have opposite signs in some rounds. These opposite signs illustrate the disagreement between the 2D proxy and the 3D target (\secref{subsec:gate}).

\begin{table}[t!]
\centering
\caption{Acceptance decisions in each round for a part (hot end, refined with the feature verifier). The combined score $J^{\mathrm{ver}}$ of the initial program is 0.499. View \texttt{tse} is the top corner view at $315^\circ$ azimuth.}
\label{tab:casestudy}
\small
\setlength{\tabcolsep}{4pt}
\begin{tabular}{clll}
\toprule
Round & Best proposal & Decision & Reason \\
\midrule
1 & 0.549 & \textbf{accepted} & $+0.050$, no view decreased \\
2 & 0.540 & rejected & below current score $+\varepsilon$ \\
3 & 0.604 & rejected & view \texttt{tse}: $\Delta = -0.067 < -\delta$ \\
4 & 0.496 & rejected & below current score \\
5 & 0.497 & rejected & below current score \\
\bottomrule
\end{tabular}
\end{table}

\subsection{A second traced refinement run}
\label{app:onerun}

\begin{figure*}[t!]
\centering
\includegraphics[width=\textwidth]{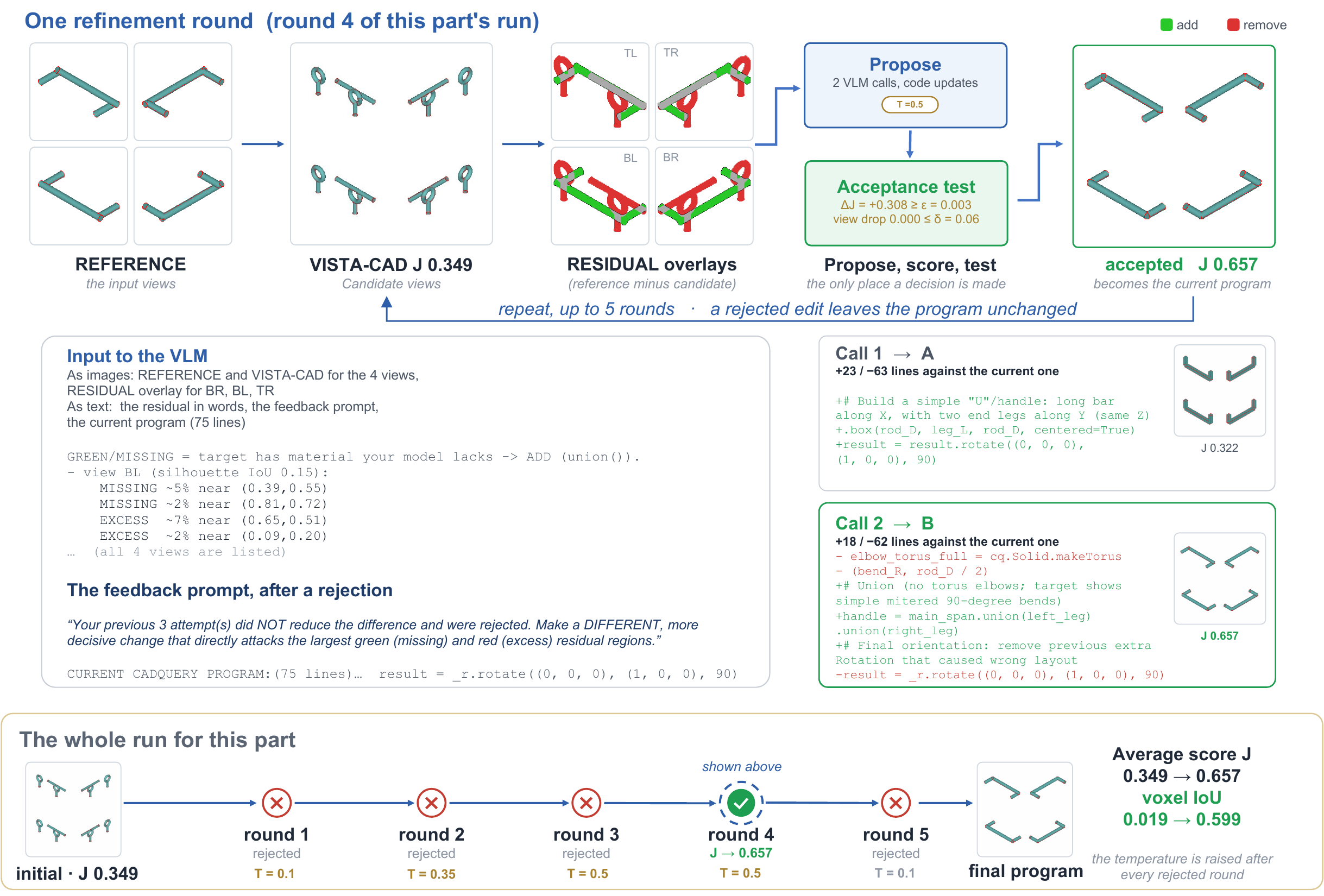}
\caption{A refinement round of a BenchCAD part (round 4 of its run, GPT-5.2 configuration with the four benchmark cameras). The better of the two proposals passes the acceptance test and raises the average score from 0.349 to 0.657. The bottom strip shows the complete run, in which the edit of round 4 is the only accepted edit. Over the run, the official voxel IoU rises from 0.019 to 0.599.}
\label{fig:onerun}
\end{figure*}

\begin{figure*}[t!]
\centering
\includegraphics[width=0.9\textwidth]{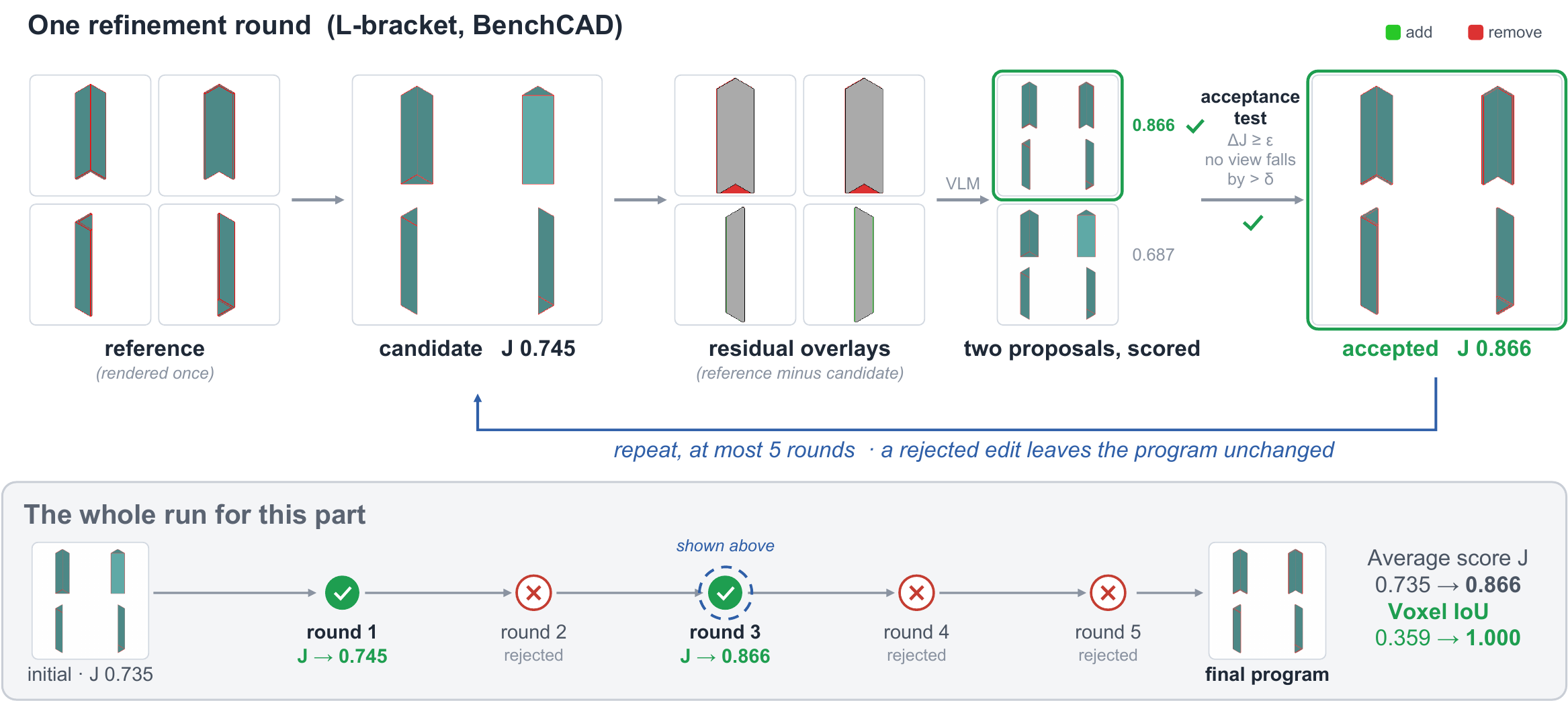}
\caption{A complete refinement run on a BenchCAD L-bracket (GPT-5.6~Sol configuration with the four benchmark cameras). The top panel shows round 3, including the reference views, the residual overlays, the two judged proposals, and the acceptance decision. In this round, a proposal passes the acceptance test and raises the average score from 0.745 to 0.866. The bottom panel shows the complete run of five rounds. Over the run, the average score rises from 0.735 to 0.866.}
\label{fig:onerun-example}
\end{figure*}

\figref{fig:onerun-example} shows a second complete refinement run, on a BenchCAD L-bracket, as a complement to \figref{fig:onerun}. Over this run, the official voxel IoU rises from 0.359 to 1.000.

\subsection{Selection of the parts in \texorpdfstring{Figure~\ref{fig:gallery}}{Figure 1}}
\label{app:gallery}

The parts in \figref{fig:gallery} were selected from the better runs of 165 parts, first by a threshold on the voxel IoU and then by hand for diversity of shape. The 165 parts are the 106 BenchCAD parts of \tabref{tab:benchcad} and the 59 ablation-sample parts of NopSCADlib and ABC for which at least one run generated geometry (\secref{sec:setup}). Each part has two runs. On BenchCAD, the two runs use the GPT-5.2 and the GPT-5.6~Sol backbones. On NopSCADlib and ABC, the two runs use the average score with and without the VLM feature verifier as acceptance criteria (\secref{subsec:judges}). The two runs of one of the 30 NopSCADlib parts did not generate geometry. For each part, we retained the better of its two runs. The better run is determined by the official voxel IoU on BenchCAD and by the unified voxel IoU of \secref{subsec:metrics} on NopSCADlib and ABC. Of the 165 parts, 96 have a final voxel IoU of at least 0.6, namely 69 BenchCAD, 14 NopSCADlib, and 13 ABC parts. From these 96 parts, we selected 50 for diversity of shape.

The cells of the figure show the geometry generated by the final programs, exported as STEP files from CadQuery on BenchCAD and as STL files from OpenSCAD on NopSCADlib and ABC. The 50 parts are scaled to fit their cells and rendered in a common scene under the same lighting. The parts shown have a mean voxel IoU of 0.83 and a minimum of 0.61. In contrast, the mean scores over the scored parts are reported in \tabref{tab:nopscad}, \tabref{tab:abc}, and \tabref{tab:benchcad}.

\section{API cost}
\label{subsec:cost}

The API calls of the system are logged, so that the complete token usage of generation and refinement can be reported. A usage logger, attached to the API client at a single point in the code, records the calls from the stages as rows of a usage log. A row contains the sample identifier, the stage, the model, the numbers of prompt, completion, cached, and reasoning tokens, and the latency. The baselines are run through the unmodified evaluation harnesses and therefore use one call per part.

On BenchCAD with the GPT-5.2 backbone, refinement uses more tokens than generation. The generation stage uses 610 calls, with 1.45M input and 0.55M output tokens over the 106 parts, whereas the loop adds 989 calls (956 of them proposer calls), with 2.68M input and 0.58M output tokens. Per part, the generation stage therefore uses on average 5.8 calls, approximately 13.7K input tokens, and approximately 5.2K output tokens. Refinement adds approximately 9 proposer calls and approximately 25.3K input and 5.5K output tokens per part. Cached tokens account for 43\% of the refinement input tokens, because the reference views are repeated across rounds. Overall, refinement uses approximately $1.9\times$ the input tokens of the generation stage ($1.6\times$ when input and output are counted together), and it raises the BenchCAD IoU-score by 0.072 (19.5\% relative).

We report tokens as the primary measure, because prices change over time, whereas token counts are measured directly. For cost estimates, we use the OpenAI list prices of July 2026, when the GPT-5.6~Sol experiments were run~\citep{openaipricingjul2026}. At these prices, GPT-5.2 cost \$1.75 per million input tokens and \$14 per million output tokens, whereas GPT-5.6~Sol cost \$5 and \$30 per million input and output tokens, respectively. On 11 October 2026, OpenAI listed GPT-5.6~Sol at promotional prices of \$4 and \$20 per million input and output tokens~\citep{openaipricing}; the GPT-5.6~Sol estimates below are therefore upper bounds on the cost at the promotional prices. GPT-4o is used only for compilation and repair, which account for a small share of the calls. At the July 2026 prices, the full system with GPT-5.2 costs an estimated ${\sim}\$0.22$ per BenchCAD part, including generation and refinement, whereas the configuration with GPT-5.6~Sol costs ${\sim}\$0.69$ (approximately \$73 for the 106 parts). These estimates do not include prompt-cache discounts and are therefore upper bounds. The GPT-5.6~Sol backbone uses fewer calls than GPT-5.2 (11.7 compared with 15.1 per part), because fewer repair steps are triggered. The additional cost of the GPT-5.6~Sol configuration therefore results from the higher unit prices and the paid reasoning tokens and is mostly attributable to output tokens.

The usage log also records the cost of the OpenSCAD ablation variants (\tabref{tab:abl-gate}). Each variant on a 30-part ablation sample uses 0.8--2.7M input and 0.22--0.74M output tokens (${\sim}\$4.5$--$15$ at GPT-5.2 prices), and each variant on the 100 ABC parts uses 1.1--1.9M input tokens. The rows of the calls are also stored in the audit files of the samples. Apart from the main runs, the full-library variants of the acceptance-criterion study (\tabref{tab:abl-judge}) use the most tokens, with 19.3--27.6M input and 4.2--5.8M output tokens per variant at $n{=}485$.

\tabref{tab:costeff} relates the tokens used to the quality obtained. On NopSCADlib, one-shot generation with GPT-5.2 uses approximately 0.5K tokens per part (218 input and 304 output tokens on average over the 485 parts) and reaches an IoU of 0.439. The generation stage uses approximately 71 times as many tokens for a 9\% improvement, whereas the full system uses approximately 200 times as many for a 29\% improvement. In absolute terms, however, the costs are small. At GPT-5.2 prices, the cost per part is approximately half a cent with one-shot generation and fifty cents with the full system. The programs generated by the more expensive methods also execute at least as reliably as those of the one-shot baselines. The one-shot baselines fail to generate renderable geometry on 0.6--13\% of NopSCADlib parts and 6--17\% of ABC parts, compared with 0.6\% and 2\% for the full system (\tabref{tab:nopscad} and \tabref{tab:abc}). In addition, the full system maintains an audit trail of its acceptance decisions. On BenchCAD with GPT-5.6~Sol, the full system uses 13 times the tokens of a one-shot call and raises the IoU-score from 0.426 to 0.608.

\begin{table}[t!]
\centering
\caption{Cost-effectiveness, given as the measured tokens per part and the IoU reached. The last column gives the change in IoU relative to the one-shot baseline of each block.}
\label{tab:costeff}
\small
\setlength{\tabcolsep}{3.5pt}
\begin{tabular}{lrcc}
\toprule
Method & Tok./part & IoU$\uparrow$ & vs.\ one-shot \\
\midrule
\multicolumn{4}{l}{\emph{NopSCADlib, $n{=}485$ (OpenSCAD)}} \\
GPT-5.2 (one-shot)      & ${\sim}0.5$K  & 0.439 & --- \\
Generation stage        & ${\sim}37$K   & 0.480 & $+9\%$ \\
\vista\ (full system)   & ${\sim}100$K  & 0.566 & $+29\%$ \\
\midrule
\multicolumn{4}{l}{\emph{BenchCAD Vision2Code, $n{=}106$ (CadQuery)}} \\
GPT-5.6~Sol (one-shot)  & ${\sim}3.6$K  & 0.426 & --- \\
\vista\ (GPT-5.6~Sol)   & ${\sim}48$K   & 0.608 & $+43\%$ \\
\bottomrule
\end{tabular}
\end{table}

\section{Ablations and run-to-run variation}
\label{app:ablations}

\subsection{Run-to-run variation}
\label{app:replicates}

We measured the run-to-run variation by running the reference configuration, which is the deployed configuration on the 30-part ablation sample, three more times with identical code, parameters, initial programs, and budget, so that only the random sampling of the proposer differs (\tabref{tab:replicates}). The mean IoUs of the four runs span a range of 0.044, with a standard deviation of approximately 0.020. The paired comparisons between a replicate and the reference run are not significant, as expected for replicates. With only three replicates, however, these comparisons indicate only that the paired test does not flag a replicate as different. They cannot be used to estimate the error rate of the paired test. A difference in means smaller than approximately 0.04 at $n{=}30$ therefore cannot, on its own, be distinguished from the difference between two runs of the same system.

The conclusions from the ablations are therefore based on complementary kinds of evidence, namely the paired counts of improvements and regressions, the consistency of the direction of the IoU change across the component removals, and the behavior of the worst cases, such as the largest regressions and the export failures. The main comparisons, in contrast, are made on the full NopSCADlib library ($n{=}485$), where the paired standard error is approximately four times smaller. At $n{=}479$, for example, the difference between refinement with the average score as its acceptance criterion with and without the feature verifier is not detectable ($+0.0005$, with a confidence interval five times narrower than the intervals at $n{=}30$ in \figref{fig:paired}). The full acceptance-criterion comparison is also run at $n{=}485$ (\tabref{tab:abl-judge}).

\begin{table}[t!]
\centering
\caption{Repeated runs of the reference configuration on the NopSCADlib ablation sample. The runs use the same initial programs and budget. $\Delta$ and W/L/tie are computed against the reference run.}
\label{tab:replicates}
\setlength{\tabcolsep}{4.5pt}
\begin{tabular}{lcccc}
\toprule
Run & IoU & $\Delta$ & 95\% CI & W/L/tie \\
\midrule
reference & 0.5464 & --- & --- & --- \\
rep.~1 & 0.5565 & $+0.0101$ & $[-0.035, +0.056]$ & 9/15/5 \\
rep.~2 & 0.5268 & $-0.0196$ & $[-0.085, +0.046]$ & 12/9/8 \\
rep.~3 & 0.5126 & $-0.0338$ & $[-0.088, +0.020]$ & 10/16/3 \\
\bottomrule
\end{tabular}
\end{table}

\subsection{Acceptance-criterion study}
\label{app:acccrit}

The variants differ in their acceptance criterion and in how the per-view condition applies to them. The per-view condition cannot be applied in the comparator variant, because the VLM comparator returns a single score for the whole set of views. Accordingly, the audit trails of this variant do not contain per-view scores. The IoU loss of the comparator variant relative to the deployed configuration is therefore attributable to two effects that cannot be separated, that of the VLM comparator as the acceptance criterion and that of the missing per-view condition. The scores used by the per-view condition also differ between the deterministic variants. In the edge-only and appearance-only variants, which are single-metric versions of the average score, the per-view condition is evaluated on the variant's own metric. The silhouette-only variant, in contrast, scores candidates by mean silhouette IoU but applies its per-view condition to the per-view scores $J_i$.

The differences in final IoU between the acceptance criteria on NopSCADlib do not appear to be explained by the number of parts on which edits pass the acceptance test of each variant. These counts cannot be compared directly, because the skip and stop thresholds are shared constants while the variants score on different scales. The appearance-only variant, for example, reaches the skip threshold more easily, because the SSIM term of the appearance metric takes values in a narrow band near the top of the range. The number of parts on which edits pass the acceptance test of this variant can therefore fall for reasons unrelated to the strictness of that test. The counts, even taken at face value, do not explain the ordering of the variants by final IoU. Edits pass the edge-only acceptance test on more parts than the other acceptance tests except the test that combines the average score with the verifier (\tabref{tab:abl-judge}). Nevertheless, the edge-only variant reaches a significantly lower final IoU than the deployed configuration. The acceptance tests therefore appear to differ mainly in the edits that pass them rather than in the number of these edits.

The weights of the average score were chosen in advance as defaults and were never fitted to evaluation data. These fixed weights are used in the average-score rows of \tabref{tab:abl-judge} and in the per-view condition of the silhouette-only variant. In addition, ranking finished programs and deciding whether local edits pass appear to be different tasks, according to a post-hoc calibration analysis in the repository. The appearance metric is the best single predictor of the ranking of finished programs by final 3D quality, yet as an acceptance criterion it is the weakest of the deterministic metrics in \tabref{tab:abl-judge}.

\subsection{Loop-component ablations}
\label{app:loopabl}

Each loop-component ablation removes one component and holds fixed the samples, the initial programs, the acceptance criterion (the average score), and the budget. The ablations are run on NopSCADlib and ABC (\figref{fig:paired}) and are reported for NopSCADlib in \tabref{tab:abl-gate}. The six removals are (i)~\emph{no margin} ($\varepsilon{=}0$), (ii)~\emph{no residual localization}, (iii)~\emph{no temperature escalation}, (iv)~\emph{one proposal per round} ($N{=}1$), (v)~\emph{no acceptance test}, and (vi)~\emph{no per-view condition} ($\delta{=}\infty$). Without residual localization, the input to the proposer includes the reference and candidate views but not the overlay images or the residual text. Without the acceptance test, the best proposal of each round is accepted, as in simple self-correction. Without the per-view condition, acceptance depends only on the margin condition, that is, on the improvement in the average score.

The ordering of the larger component effects, unlike that of the smaller effects, is robust to the choice of reference run. The component removals lower the IoU, in the paired comparison, relative to the shared reference run (\figref{fig:paired}), with the largest losses resulting from removing the per-view condition and the acceptance test. We also recomputed the differences relative to the pooled mean of the four runs of the reference configuration, because this reference run lies about 0.014 above the mean of its three replicates. Against this pooled reference, the margin difference changes sign and the residual-localization difference vanishes, whereas the differences for temperature escalation, the number of proposals, the acceptance test, and the per-view condition remain negative and in the same order. We therefore claim only the ordering of these four larger effects. This ordering is determined mainly by the removals of the acceptance test and the per-view condition. We treat the margin and residual-localization effects as within the run-to-run variation.

Without the acceptance test, the loop lowers the diagnostic-gauge IoU of many of the samples that it edits. In the variant without the acceptance test, an edit is accepted on almost every sample, whereas on one third of the samples the final program is worse than the initial program, with a worst case of $-0.44$ on the diagnostic gauge (\tabref{tab:abl-gate}). The variant also generates an additional program whose STL export fails and which scores zero under metrics weighted by the export success rate. The export of another part fails regardless of the variant, including the deployed configuration. On ABC, removing the acceptance test degrades surface fidelity rather than the voxel IoU of the unified scorer. In this variant, the mean diagnostic-gauge IoU on ABC decreases across rounds instead of increasing, with the final programs of 16 of the 30 samples scoring below their initial programs. The Chamfer distance also increases by 15\%, although the paired voxel-IoU difference is close to zero.

Removing only the per-view condition causes a larger mean loss than removing the entire acceptance test, although these losses are not established at $n{=}30$. Without the per-view condition, improvements and regressions remain balanced in number, whereas the mean difference is the largest in the study. Most samples therefore appear to be unaffected, whereas a few lose a large part of their IoU, by up to 0.34 on the diagnostic gauge. The variant without an acceptance test, however, makes more samples worse (\tabref{tab:abl-gate}). The large losses without the per-view condition appear to be attributable to acceptance based only on the average score. Edits that appear plausible in 2D but are incorrect in 3D pass under such acceptance (\ref{subsec:casestudy}), because these edits raise the average score while lowering the score of a view.

The loop components that use the metrics of the deterministic judge appear to have little effect on ABC. The removals have little effect on this benchmark, and even the variant with one proposal per round reaches a positive mean difference, although this difference is not established (\figref{fig:paired}). This pattern is consistent with the main ABC results, in which refinement does not significantly change the mean IoU (\tabref{tab:abc}).

The full acceptance test reduces 3D regressions on the diagnostic gauge but does not prevent them (\tabref{tab:abl-gate}). The remaining regressions are consistent with the disagreement between the average score and the diagnostic gauge (\secref{subsec:gate}). On NopSCADlib, the regression rate is 40\% lower with the full acceptance test than without it. On ABC, the full acceptance test also prevents the mean diagnostic-gauge IoU from decreasing across rounds, and it does not cause an export failure of its own.

\subsection{Refinement budget}
\label{app:budget}

On NopSCADlib, the final IoU and CD improve with the refinement budget, with diminishing returns. For $K \in \{0, 5, 8\}$ rounds, IoU increases from 0.462 to 0.546 and then to 0.562, while CD decreases from 0.062 to 0.053 and then to 0.047. The first five rounds thus add 0.085 in IoU, whereas three additional rounds add a further 0.016 at approximately $1.5\times$ the loop tokens of $K{=}5$. Quality has therefore not reached its maximum at the standard budget. In the $K{=}8$ variant, edits pass the acceptance test on 27 of 30 samples (compared with 24 of 30 at $K{=}5$), while some parts still improve substantially in late rounds (for example, a bearing block improves from 0.31 to 0.86). In the paired comparison, however, the $K{=}8$ increment is $+0.016$ (\figref{fig:paired}), which is within the run-to-run variation at $n{=}30$. We therefore claim only the direction of the effect and the individual examples, not an established mean effect. Reducing the number of proposals $N$ from 2 to 1 lowers IoU by 0.033 and approximately halves the proposer tokens (\tabref{tab:abl-gate}). Together, $K$ and $N$ thus determine a trade-off between quality and cost, in which the configuration $N{=}1$, $K{=}5$ uses fewer tokens and the configuration $N{=}2$, $K{=}8$ reaches higher quality. Throughout the paper, we report $K{=}5$ and $N{=}2$ as the standard configuration, which was chosen before these measurements and was not tuned to them.

\subsection{System decomposition}
\label{app:decomp}

We evaluate the two stages of the system separately, and on the 30-part ablation samples we also vary the input mode within the generation stage. On NopSCADlib, structured multimodal generation alone exceeds the strongest one-shot baseline (0.462 compared with 0.380 on this sample); the refinement loop adds the largest increment, 0.085 in IoU, with CD decreasing from 0.062 to 0.053. On ABC, in contrast, the corresponding increment at $n{=}100$ cannot be distinguished from zero for the acceptance criteria tested ($-0.011$ for the average score and $+0.004$ for the average score with the verifier). On BenchCAD, the increment of the loop, measured within each backbone on identical parts from that backbone's fixed initial programs, grows from 0.072 with GPT-5.2 (0.369 to 0.441) to 0.150 with GPT-5.6~Sol (0.458 to 0.608, reconstructed from the audit trail, \tabref{tab:benchcad}). The increment of the loop over the generation stage is therefore positive on NopSCADlib and BenchCAD but cannot be distinguished from zero on freeform ABC (\tabref{tab:nopscad} and \tabref{tab:abc}).

Within the generation stage, generation from multimodal input reaches the highest IoU. Text-only generation reaches an IoU of 0.444 (CD 0.071), image-only generation reaches 0.374 (CD 0.073), and generation from the combined multimodal input reaches 0.462 (CD 0.062). The advantage of multimodal input over text alone ($+0.018$), however, is within the run-to-run variation, whereas only the deficit of the image-only mode ($-0.088$) exceeds this variation. Image-only generation is not better than one-shot GPT-5.2 on this sample (0.380). The advantage of the system therefore does not appear to be attributable to the number of calls alone, although a compute-matched baseline would be needed to establish this conclusion (\secref{subsec:limitations}).

\subsection{Preliminary studies of VLM self-correction}
\label{app:prelim}

The preliminary studies were run with a development version of \craft that included a stage of free-form VLM self-correction, the correction step of \craft described in \secref{sec:introduction}. In this stage, a VLM compares renders of the part with the input views and generates a patch, which is applied without a geometric check. On ten Zero-to-CAD samples with image input~\citep{zerotocad2026}, disabling this stage raised the mean voxel IoU from 0.405 to 0.522, although only nine of the ten samples could be scored with the stage disabled. In a separate run whose edits were audited, the five edits applied by the stage lowered the voxel IoU. A structured version of VLM self-correction extracted features from the views separately, compared them symbolically, and applied targeted edits. Even this version was limited by errors in the features extracted by the VLM. The acceptance test of this structured version was deterministic and ensured that an edit could at worst leave the program unchanged. An edit was accepted only if the mean silhouette IoU against the input views rose by at least 0.005. This acceptance test, unlike that of \vista, used silhouettes alone, did not have a per-view condition, and matched each input view with the most similar render of the candidate up to in-plane rotation and reflection, because the cameras of the input views were unknown. \vista therefore uses the VLM only to propose local edits, the task for which the VLM appears useful, and leaves the acceptance decisions to the deterministic judge, which scores the rendered geometry.

\section{Benchmark-specific results}
\label{app:supp}

\subsection{Largest regressions on ABC}
\label{app:abc}

The large regressions on ABC examined in this study appear to be attributable either to an orientation mismatch or to a measurement artifact of the unified scorer. On part \texttt{0228392}, the initial program generates a part that has the correct shape but is modeled along a different axis from that of the reference (\secref{subsec:views}). The initial program of this part has an IoU of 0.955 but an average score of only 0.20. Two edits that raise the average score from 0.20 to 0.47 therefore pass the acceptance test, although they reduce the voxel IoU from 0.955 to 0.448. The edits also pass the per-view condition, because the scores of the views rise as the part is reshaped toward the reference views. These edits are the freeform counterpart of the edits that appear plausible in 2D but are incorrect in 3D (\ref{subsec:casestudy}). On part \texttt{0012749}, in contrast, the regression is a measurement artifact of the unified scorer. The diagnostic gauge scores the final program of this part at an IoU of 0.98 with a CD of 0.015, the same CD as reported by the unified scorer. The voxel IoU of the unified scorer, however, is only 0.45, because, at the $128^3$ resolution, the voxelized surface of the final part has an opening that is not sealed by the closing step. The fill step therefore leaves the interior of the part empty, so that the unified scorer counts only its surface shell, whereas the diagnostic gauge, which uses a coarser grid, fills the interior.

\subsection{BenchCAD Vision2Code}
\label{app:benchcad}

Up-axis selection and the execution repair inside the loop address failures scored as zero or near zero by BenchCAD. A correct solid on an incorrect base plane, for example, scores about 0.04. Up-axis selection corrects the base plane with three additional renders and without an LLM call. Execution repair inside the loop corrects programs that fail to execute, with a GPT-4o call for each failure. The \vista\ configurations with GPT-5.2 are the only methods in \tabref{tab:benchcad} with full execution, probably because of execution repair.

The full system recovers some parts on which one-shot generation scores near zero, but it scores lower on others. With GPT-5.6~Sol, for example, the score of a washer rises from 0.04 with one-shot generation to 0.99 with the full system, and the score of a slotted plate rises from 0.02 to 0.83. On 19 of the 106 parts, however, the full system scores lower than one-shot generation with the same model. For a torus link, one-shot generation scores 0.92, whereas the full system scores 0.11. In these cases, the IR-based initialization appears to perform worse than the model alone. An initial program with incorrect topology limits the IoU that can be reached, because the loop edits within the topology of its initial program (\secref{subsec:limitations}). In future work, the loop could be run on one-shot initial programs, a change that may allow the loop to recover the parts on which the IR-based initialization performs worse.

\subsection{Single-view input}
\label{app:singleview}

In the single-view study, the input to the methods is only the top-right image (TR) of the $2{\times}2$ BenchCAD image, which shows the part from the $(1,1,1)$ direction. BenchCAD 2.0 uses a related input, in which the position $(1,1,1)$ of one camera is stated exactly and the directions of the other three cameras are stated only approximately, because each is rotated by an undisclosed 3 to $8^\circ$~\citep{benchcad2repo2026}. The 30 parts of the study were drawn from the 106 parts of \tabref{tab:benchcad} in a second random draw, again with seed 42. Within \vista, the stages, including the deterministic judge, use only the TR view. The other three views are cropped from the input image only after the final program is determined, and they are used only for reporting. The input to the one-shot baselines is also only the TR view, which is passed through the benchmark's harness with a prompt that is changed only where it describes the cameras.

The four-view columns of \tabref{tab:singleview} are taken from the runs of \tabref{tab:benchcad} on these 30 parts, with two exceptions. First, one-shot GPT-5.2 was run only on these 30 parts, so that the GPT-5.2 configuration of \vista has a one-shot baseline with the same backbone. Second, the four-view entries of one-shot GPT-5.6~Sol are taken from a separate run on the same parts (footnote~b of \tabref{tab:singleview}). The two one-shot runs of GPT-5.6~Sol differ in official IoU-score by 0.075 on these parts. One-shot generation therefore also varies from run to run at $n{=}30$.

The rows of \tabref{tab:singleview} report two scores, which differ in whether the rotation of the predicted solid is aligned before scoring. The first is the benchmark's official score as recorded by the run. The official scorer normalizes position and scale but does not search over rotations and therefore assigns a low score to a correct shape in an incorrect orientation. The second is the aligned $128^3$ voxel IoU of \secref{subsec:metrics}. The aligned scorer evaluates the same STEP files as the official scorer. For these scores, the confidence intervals are percentile bootstrap intervals (\ref{subsec:config}).

The edits accepted in the single-view study do not appear to lower the average score on the three views that are withheld from the loop. We check these held-out views instead, because the per-view condition cannot be tested in the single-view study. With one view, $J = J_1$; an edit that passes the margin condition of \eqnref{eq:gate} therefore also passes the per-view condition. Edits that raise the average score while lowering the score of a view fail the per-view condition (\secref{subsec:gate}), whereas in the single-view study such edits could lower only the scores of the held-out views. With GPT-5.2, at least one edit passed the acceptance test on 24 of the 30 parts, on which the average score on the held-out views did not decrease. The mean of the average scores over the 30 parts rises from 0.487 to 0.576 on the held-out views and from 0.491 to 0.583 on the input view. With GPT-5.6~Sol, at least one edit passed the acceptance test on 19 of the 28 parts whose programs executed, on which the held-out score did not decrease. The means of the average scores rise from 0.582 to 0.678 on the held-out views and from 0.594 to 0.692 on the input view. The accepted edits therefore do not appear to be specific to the input camera. This check, however, uses the same deterministic judge whose scores determined which edits were accepted. In addition, the four benchmark cameras are arranged in two opposite pairs, such that one of the held-out cameras looks along the direction opposite to the TR camera, and the silhouette of the part in that view is the mirror image of the input silhouette. The 3D scores of \tabref{tab:singleview} therefore remain the direct measure of whether the edits improve the part. \figref{fig:singleview} (\secref{subsec:gate}) shows a single-view run on a fan shroud.

Most of the official single-view margin of \vista over one-shot GPT-5.6~Sol is attributable to the orientation of the solids generated by one-shot GPT-5.6~Sol. We measured the effect of orientation by aligning the predicted solids to the reference with the alignment procedure of \secref{subsec:metrics} and then applying the official $64^3$ scorer unchanged. With this alignment, the score of one-shot GPT-5.6~Sol from the TR view increases from 0.332 to 0.508, whereas the score of \vista increases only from 0.526 to 0.546. The margin therefore decreases from 0.194 to 0.038. One-shot GPT-5.6~Sol therefore appears to generate the correct shape in an incorrect orientation on many parts when its input is one view. \vista, in contrast, renders the candidates from the same camera as the input view, and it chooses the up-axis of the initial solid by the average score (up-axis selection, \ref{subsec:languages}). Nevertheless, the inputs to \vista\ and to one-shot GPT-5.6~Sol contain the same information about orientation, because the one-shot prompt states the camera position. Moreover, recovering the pose of the reference from the input views is part of the task, because the benchmark scores the solid in this pose.

Part of the four-view margin of \vista\ over one-shot GPT-5.6~Sol in \tabref{tab:benchcad} may also be attributable to orientation, although the evidence for four views is less direct. With four views, the difference between \vista and one-shot GPT-5.6~Sol on the 30 parts of the single-view study is 0.129 under the official scorer and 0.065 under the aligned scorer (\tabref{tab:singleview}). The reduction, however, cannot be attributed to pose alone, because the aligned scorer also differs from the official scorer in grid resolution and solid fill.

\end{document}